\documentclass{article}

 \usepackage[preprint]{neurips_2026}

\usepackage[utf8]{inputenc}
\usepackage[T1]{fontenc}
\usepackage{hyperref}
\usepackage{url}
\usepackage{booktabs}
\usepackage{amsfonts}
\usepackage{nicefrac}
\usepackage{microtype}
\usepackage{xcolor}
\RequirePackage{amsmath}
\usepackage{multirow}
\usepackage{graphicx}
\usepackage{booktabs}
\usepackage{wrapfig}
\usepackage{caption}
\usepackage{enumitem}
\newcommand{\best}[1]{\textbf{#1}}
\title{U-MVP: Encode Locally, Decode Globally for Feed-Forward 3D Gaussian Splatting}

\author{%
  \begin{tabular}{ccc}
    \textbf{Seungkwon Yang\textsuperscript{*}} &
    \textbf{Gyeongjin Kang\textsuperscript{*}} &
    \textbf{Hwasik Jeong} \\[1mm]
    \textbf{Byeongjin Kang} &
    \textbf{Hyeongbhin Cho} &
    \textbf{Eunbyung Park\textsuperscript{$\dagger$}}
  \end{tabular}
  \\[5mm]
  Yonsei University
  \\[2mm]
  {\small \textsuperscript{*}Equal contribution \qquad \textsuperscript{$\dagger$}Corresponding author}
}

\begin{document}
\maketitle

\begin{abstract}
Multi-view transformers for feed-forward 3D reconstruction must jointly solve two tasks. They need to extract precise per-view features and reason about cross-view geometric correspondences. Existing architectures distribute cross-view attention across the network without distinguishing the roles of individual layers, leaving each layer to handle both objectives together. We revisit this design through a layer-wise probing analysis of feed-forward geometry transformers and observe that trained models tend to divide these two roles across layers. Early layers tend to specialize in per-frame feature extraction, while spatial cognition and cross-view reasoning emerge predominantly in later layers. This suggests that separating the two roles across the network can allocate compute more effectively. Building on this observation, we propose U-MVP, a U-shaped multi-view transformer for feed-forward 3D Gaussian Splatting that reflects this structure in the architecture itself. The encoder applies frame-wise attention to preserve per-view detail, the decoder introduces multi-view attention for cross-view geometric reasoning, and skip connections fuse the two streams so that appearance and geometry are recombined at decoding time. To scale to dense view regimes, we replace several global interaction blocks at the bottleneck with a grouping and swapping scheme that preserves cross-view information flow at lower cost. U-MVP performs competitively with feed-forward and optimization-based baselines across a wide range of view settings, generalizes to unseen datasets, and achieves strong results on 3D reconstruction and novel view synthesis. Project page: \url{https://yang-gwon2.github.io/UMVP/}.
\end{abstract}

\section{Introduction}

Recovering the 3D structure of a scene from a collection of 2D images is a long-standing problem in computer vision, with applications ranging from robotics~\cite{escontrela2025gaussgym, huang2026pointworld} and autonomous driving~\cite{tian2025drivingforward, lu2025infinicube} to augmented reality~\cite{zhai2025splatloc} and 3D content creation~\cite{xu2024instantmesh, zhang2024relitlrm}. Images taken from different viewpoints provide complementary observations of the same scene, and its 3D structure is recovered by relating these observations to one another. This involves determining which pixels correspond, how the cameras are arranged, and where surfaces lie in space. Modeling interactions across views is therefore the common thread of stereo matching~\cite{wen2025foundationstereo, wen2025fast}, structure-from-motion~\cite{schoenberger2016sfm}, multi-view stereo~\cite{schoenberger2016mvs}, and novel view synthesis~\cite{mildenhall2021nerf, kerbl20233dgs}.

Classical pipelines recover 3D structure in stages. They extract features from each image, match them across views, triangulate, and refine the result through iterative optimization.
Recent learning-based methods instead collapse the entire pipeline into a single feed-forward network, and transformers~\cite{vaswani2017attention} have proven especially well suited to this role. By treating patches from all input images as one token sequence, self-attention lets any patch attend to any other in any view, so correspondences are learned rather than engineered. Building on this property, recent models map image tokens directly to 3D representations such as point clouds~\cite{wang2024dust3r, wang2025vggt, lin2025depth} or 3D Gaussians~\cite{ziwen2025long, zhang2024gs, kang2025multi}. They reconstruct a scene in a single forward pass, without explicit matching or per-scene optimization.

Applying attention across all views and all layers, however, becomes a significant bottleneck as the number of input views grows, since its cost scales quadratically with the total number of tokens. This has motivated a growing body of work on scalable multi-view architectures, particularly for posed feed-forward 3D Gaussian Splatting (3DGS).
Long-LRM~\cite{ziwen2025long} largely replaces attention with Mamba-based state-space models to achieve linear scaling, iLRM~\cite{kang2025ilrm} routes cross-view interaction through a compact scene representation, and MVP~\cite{kang2025multi} organizes attention into a dual hierarchy along the spatial and view axes. Through these efforts, the number of input views has grown from 4 in GS-LRM~\cite{zhang2024gs} to 256 in MVP, and feed-forward models now reach quality comparable to optimization-based 3DGS~\cite{kerbl20233dgs, yu2024mip, lu2024scaffold} within seconds. In parallel, geometry-free methods~\cite{jin2024lvsm, zhang2026test, lagernvs2026} render novel views directly with a network instead of predicting an explicit 3D representation, at the cost of a network forward pass for every rendered view.

These scalable architectures make cross-view interaction cheaper; we ask instead where in the network it is most worth investing. Existing designs allocate cross-view attention uniformly across layers or by resolution stage, rather than according to the roles that individual layers play.
To answer this question, we examine where the compute of a multi-view transformer currently goes and where cross-view reasoning tends to occur, which leads to two observations.

\textbf{Where does a multi-view model spend its compute?}
In MVP, a considerable share of the compute is devoted to per-frame processing rather than to cross-view reasoning. The module that fuses multi-resolution features for the final prediction operates on each frame independently, yet it accounts for a substantial portion of the inference time, especially when only a few views are given. By comparison, the cross-view attention layers, which are central to multi-view reasoning, account for a relatively smaller part of the overall budget.

\textbf{Where does cross-view reasoning occur?}
Our layer-wise probing of a multi-view transformer suggests that cross-view reasoning occurs mostly in later layers. Early layers tend to attend within each view and build per-frame features, whereas deeper layers become sensitive to cross-view geometric consistency and selectively gather information from other views. This trend holds across the tested view counts and agrees with prior analyses of learned geometric priors~\cite{bratulic2025geometric} and with designs that separate per-frame processing from cross-frame modeling~\cite{bai2026causality, lin2025depth}.

These observations motivate U-MVP, a U-shaped multi-view transformer that reorganizes the components of MVP around them. Its encoder extracts per-view features with frame-wise attention, its decoder performs cross-view reasoning as it restores spatial resolution, and lightweight skip connections in the spirit of U-Net~\cite{ronneberger2015unet} replace the aggregation module. The two paths complement each other: the frame-wise encoder preserves high-frequency appearance details, the cross-view decoder builds geometry-aware representations, and the skip connections let the final prediction draw on both. At the bottleneck, MVP still applies global attention across all views, whose cost grows quadratically with the number of views. We replace several of these layers with view-swapped group-wise attention, which preserves cross-view information flow at a lower cost.

Our contributions are summarized as follows.
\begin{itemize}[leftmargin=*,nosep]
    \item We analyze feed-forward multi-view transformers and find that a large share of MVP's compute goes to per-frame aggregation and that cross-view reasoning tends to emerge in later layers.
    \item We propose U-MVP, which reflects these observations through a frame-wise encoder, a cross-view decoder, skip-connected fusion, and a group-swap bottleneck.
    \item On DL3DV, U-MVP reaches higher PSNR than the compared feed-forward 3DGS methods from 16 to 256 input views, and its PSNR is similar to or higher than that of optimization-based 3DGS. It also surpasses geometry-free methods from 128 input views onward while rendering faster at every view count. Results on unseen datasets are comparable to those of the baselines, and the method can also be applied in the unposed setting.
\end{itemize}

\section{Method}
\subsection{Preliminaries}
\textbf{Problem setting.}
Given $N$ input images $\{I_i\}_{i=1}^{N}$, where $I_i \in \mathbb{R}^{H \times W \times 3}$, with their camera parameters $\{\pi_i\}_{i=1}^{N}$, where each $\pi_i = (K_i, E_i)$ consists of the intrinsics $K_i$ and the extrinsics $E_i \in SE(3)$, a feed-forward model $f_\theta$ predicts a set of 3D Gaussian primitives in a single forward pass,
\begin{equation}
\mathcal{G} = f_\theta\big(\{(I_i, \pi_i)\}_{i=1}^{N}\big) = \{(\mu_g, s_g, q_g, \alpha_g, c_g)\}_{g=1}^{N_\mathcal{G}},
\label{eq:problem}
\end{equation}
where each Gaussian is described by its position $\mu_g \in \mathbb{R}^3$, scale $s_g \in \mathbb{R}^3$, rotation quaternion $q_g \in \mathbb{R}^4$, opacity $\alpha_g$, and color $c_g$, where the latter two are view-dependent.
Following prior work~\cite{zhang2024gs, kang2025multi}, we adopt pixel-aligned prediction, in which one Gaussian is predicted for each input pixel, so that $N_\mathcal{G} = N \times H \times W$.
The predicted Gaussians are rendered into a target view with camera $\pi_t$ by a differentiable rasterizer $\mathcal{R}$, yielding $\hat{I}_t = \mathcal{R}(\mathcal{G}, \pi_t)$.
Because rendering is differentiable, $f_\theta$ is trained end-to-end by comparing $\hat{I}_t$ with the ground-truth image $I_t$ over a set of target views.

\textbf{Multi-view Pyramid Transformer.}
MVP~\cite{kang2025multi} is a feed-forward model that reconstructs 3D Gaussians from $N$ posed input images.
Its core component is a dual attention hierarchy that operates along two complementary axes.
Along the inter-view axis, the scope of attention widens over three stages, starting from frame-wise self-attention in Stage 1, moving to group-wise self-attention over consecutive subsets of $M$ views in Stage 2, and ending with global self-attention across all $N$ views in Stage 3.
Along the intra-view axis, depthwise strided convolutions reduce the spatial resolution between stages, so that tokens in Stages 1, 2, and 3 correspond to patch sizes of 8, 16, and 32, while the hidden dimension doubles at each stage.
Features from all three stages are then fused by a Pyramidal Feature Aggregation (PFA) module, which upsamples and merges them along a top-down residual path, and a linear head decodes the resulting tokens into per-pixel 3D Gaussian primitives~\cite{kerbl20233dgs}.
This hierarchical design allows MVP to achieve competitive reconstruction quality at a low inference cost, and we adopt it as the starting point of our work.

\subsection{Architectural Investigation}
\label{sec:investigation}

\begin{wrapfigure}{r}{0.5\textwidth}
  \begin{center}
  \vspace{-5mm}
    \includegraphics[width=0.90\linewidth, trim=0 0 0 10]{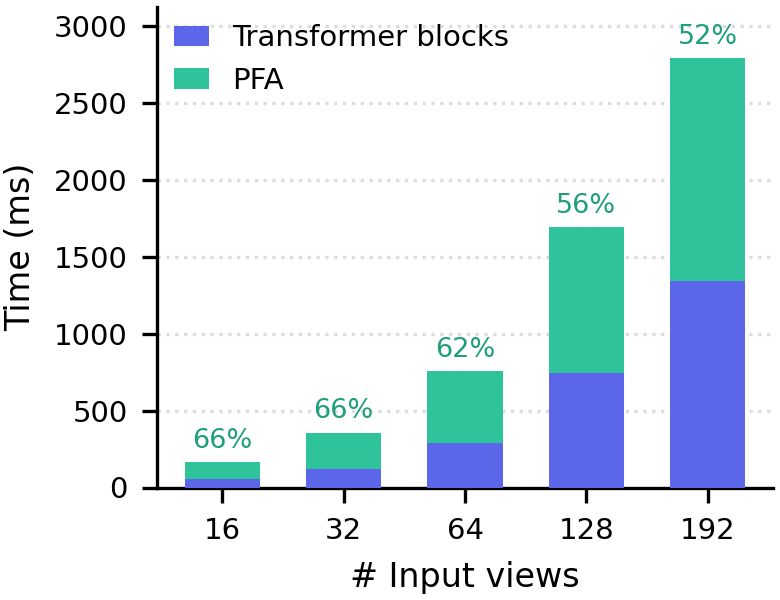}
    \caption{\textbf{Latency breakdown of MVP.} Inference time of the transformer blocks and the PFA module across input view counts on a single RTX PRO 6000 GPU. Much of the latency comes from the frame-wise PFA module rather than multi-view attention.}
    \label{fig:inf_profile}
    \end{center}
    \vspace{-5mm}
\end{wrapfigure}

\textbf{Feature aggregation.}
Although MVP is designed around multi-view attention, a considerable portion of its cost is spent elsewhere. As shown in Fig.~\ref{fig:inf_profile}, the convolutional PFA module, which operates on each frame independently, accounts for more than half of the total latency at every view count, reaching 66\% at sparse views. The transformer blocks, which contain cross-view attention, take up only the remaining share. This suggests that the compute budget could be allocated more effectively. We therefore replace PFA with a light U-Net~\cite{ronneberger2015unet} style design, in which features from earlier encoder layers are fused into the decoder through skip connections at progressively finer resolutions (Sec.~\ref{sec:architecture}). This design aims to retain multi-scale aggregation at a lower cost, so that more of the budget can be directed toward the cross-view attention layers that support multi-view consistency.

\begin{wrapfigure}{r}{0.4\linewidth}
\centering
\vspace{-1em}
\includegraphics[width=\linewidth]{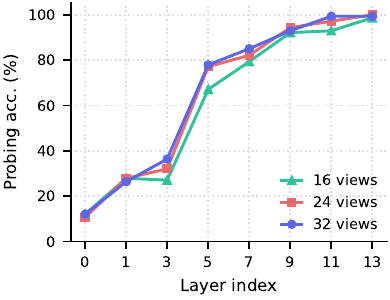}
\vspace{-1.5em}
\caption{Pose inconsistency probing accuracy per layer. L0 is frame-wise and therefore serves as a noise floor.}
\label{fig:probe}
\vspace{-3mm}
\end{wrapfigure}

\noindent\textbf{Layer-wise probing analysis.}
Inspired by work on decomposing temporal causality in video diffusion models~\cite{bai2026causality}
and on geometric priors in multi-view transformers~\cite{bratulic2025geometric}, we study how global attention layers encode geometry through cross-view interaction.
We train a 3DGS model for posed novel view synthesis on DL3DV~\cite{ling2024dl3dv} with 15 alternating attention~\cite{wang2025vggt} layers arranged as 1/2/9/2/1 across fine, mid, coarse, mid, and fine stages.
The first and last layers, the only ones at the finest resolution, are frame-wise, giving one global layer in each mid stage and five in the coarse stage. To assess spatial cognition~\cite{li2025cameras}, we introduce one incorrect camera pose into the input image and camera pairs and test whether each layer can identify it. At every global layer, a lightweight linear head outputs one scalar per token; the scalars are averaged per view, and a softmax across views gives the probability of each view being the corrupted one. We also probe the first frame-wise layer (L0), which has no access to other views and thus serves as a noise floor. As shown in Fig.~\ref{fig:probe}, accuracy stays relatively close to this floor in the early layers and rises sharply at L5, approaching 100\% in the last layers.

\begin{figure}[!h]
    \centering
    \includegraphics[width=1.0\textwidth]{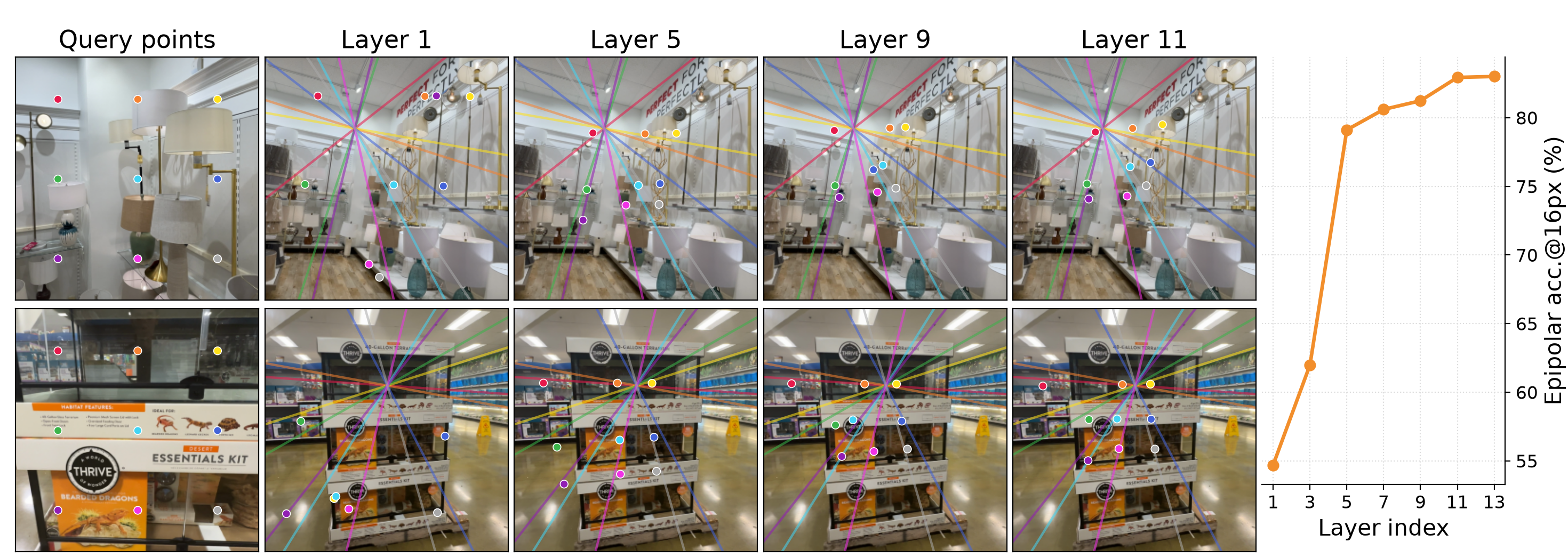}
    \caption{\textbf{Cross-view correspondence in global attention.} Left: most attended location for each query point, with its epipolar line (selected examples). Right: fraction of attended locations within 16 pixels of the epipolar line.}
    \label{fig:cross-view_interact}
\end{figure}

To see how this geometric awareness arises, we examine where each token attends in the other views.
For a query token, we take the location in another view that receives the most attention, averaged over heads, and measure its distance to the epipolar line of the query given by the input camera poses. We report the fraction of queries within 16 pixels of the line, averaged over the test scenes. In the examples of Fig.~\ref{fig:cross-view_interact} (left), the attended locations in early layers scatter across the target image, whereas in deeper layers they increasingly align with the epipolar lines, and the fraction of aligned locations rises accordingly (right). Both analyses show the same transition around L5, indicating that cross-view reasoning emerges progressively as layers get deeper, where most layers already operate at coarse resolution and global attention is cheap. We take these observations as suggestive motivation for a frame-wise encoder followed by a cross-view decoder, whose merits are ultimately validated empirically in Sec.~\ref{sec:experiments}.

\vspace{-3mm}

\subsection{Overall Architecture}
\label{sec:architecture}
\begin{figure}[t]
    \centering
    \vspace{+5mm}
    \includegraphics[width=1.0\textwidth]{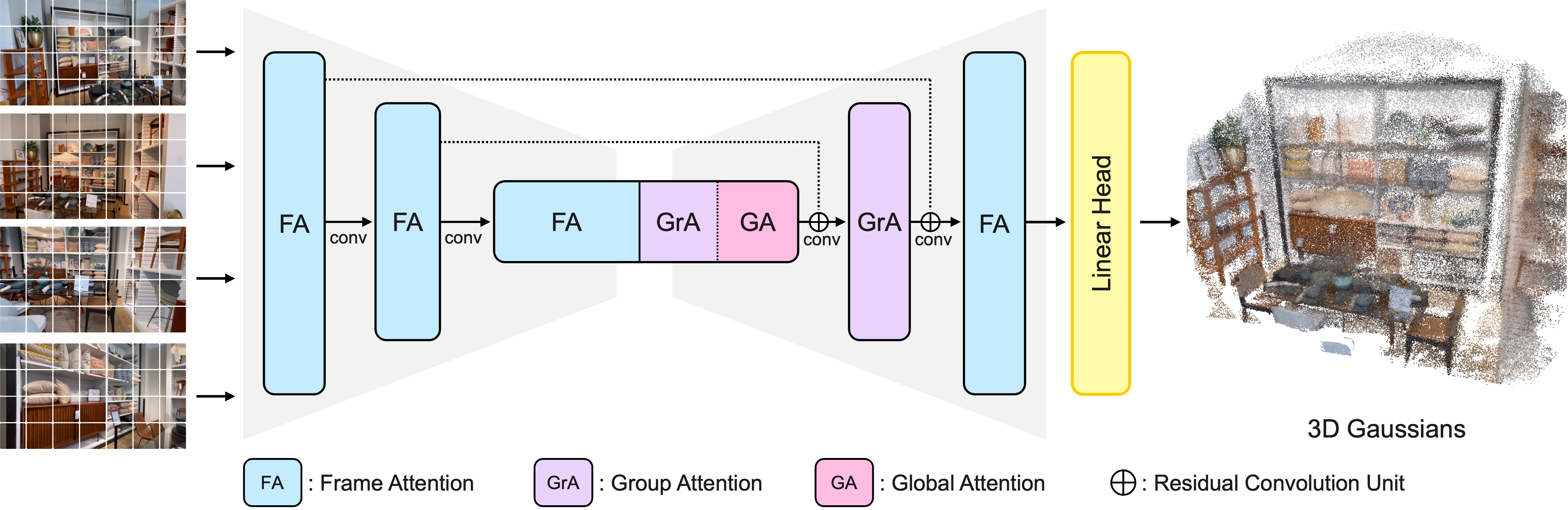}
    \caption{\textbf{Overview of U-MVP.} The encoder extracts multi-resolution per-view features with frame-wise attention. The decoder restores spatial resolution while performing group-wise, global, and frame-wise attention, and fuses encoder features through skip connections. A linear head then predicts pixel-aligned 3D Gaussians from the final tokens.}
    \label{fig:overall_architecture}
    \vspace{-5mm}
\end{figure}
Building on the observations in Sec.~\ref{sec:investigation}, we design U-MVP so that per-view feature extraction and cross-view reasoning take place in separate parts of the network.
To this end, U-MVP reorganizes the dual attention hierarchy of MVP into a U-Net~\cite{ronneberger2015unet} topology, as illustrated in Fig.~\ref{fig:overall_architecture}.
An encoding path processes each view independently with frame-wise self-attention at three resolution levels, and a decoding path introduces cross-view attention as it progressively restores spatial resolution.
The two paths share a bottleneck at the coarsest resolution and are connected by skip connections, and a linear head decodes the final tokens into the 3D Gaussians of Eq.~\ref{eq:problem}.

\noindent\textbf{Image and pose encoding.}
For each input view, we compute a Plücker ray map $P_i \in \mathbb{R}^{H\times W\times 9}$ from the camera $\pi_i$, where each pixel's ray is represented by its origin $o$, direction $d$, and their cross product $o \times d$.
The ray map is concatenated with the normalized image $I_i \in [-1, 1]^{H\times W\times 3}$ along the channel dimension, and the resulting 12-channel tensor is divided into non-overlapping patches of size $p_1 \times p_1$ with $p_1 = 8$ and linearly projected into a grid of $h_1 \times w_1$ tokens of dimension $d_1$, where $h_1 = H/p_1$ and $w_1 = W/p_1$.
We prepend four register tokens~\cite{darcet2023register} to each view and encode spatial positions with relative positional embeddings~\cite{li2025cameras, su2024roformer}, computed at each resolution level.

\noindent\textbf{Frame-wise encoder.}
The encoding path consists of three blocks $\mathcal{E}_1$, $\mathcal{E}_2$, and $\mathcal{E}_3$ with $L^{\text{enc}}_1$, $L^{\text{enc}}_2$, and $L^{\text{enc}}_3$ layers.
Block $\mathcal{E}_l$ operates on a grid of $h_l \times w_l$ image tokens per view with embedding dimension $d_l$, where $h_l = H/p_l$ and $w_l = W/p_l$, and each token covers an image region of $p_l \times p_l$ pixels with $p_l \in \{8, 16, 32\}$ for $l = 1, 2, 3$.
All layers in the encoder apply self-attention within each view only, so the image tokens and register tokens of each view are processed independently of the other views.
Between consecutive blocks, the image tokens of each view are reshaped into a 2D feature map and downsampled by a factor of 2 in each spatial dimension with a depthwise strided convolution, which also increases the embedding dimension from $d_l$ to $d_{l+1}$.
Each downsampling step therefore doubles the patch size $p_l$ and reduces the number of image tokens per view to one quarter. At each step, the prepended register tokens are projected to $d_{l+1}$ with a linear layer.
Before each downsampling step, the feature maps $F^{\text{enc}}_1 \in \mathbb{R}^{d_1 \times h_1 \times w_1}$ and $F^{\text{enc}}_2 \in \mathbb{R}^{d_2 \times h_2 \times w_2}$ are kept for the skip connections to the decoder.

\begin{wrapfigure}{r}{0.4\textwidth}
  \begin{center}
    \includegraphics[width=0.8\linewidth, trim=0 0 0 10]{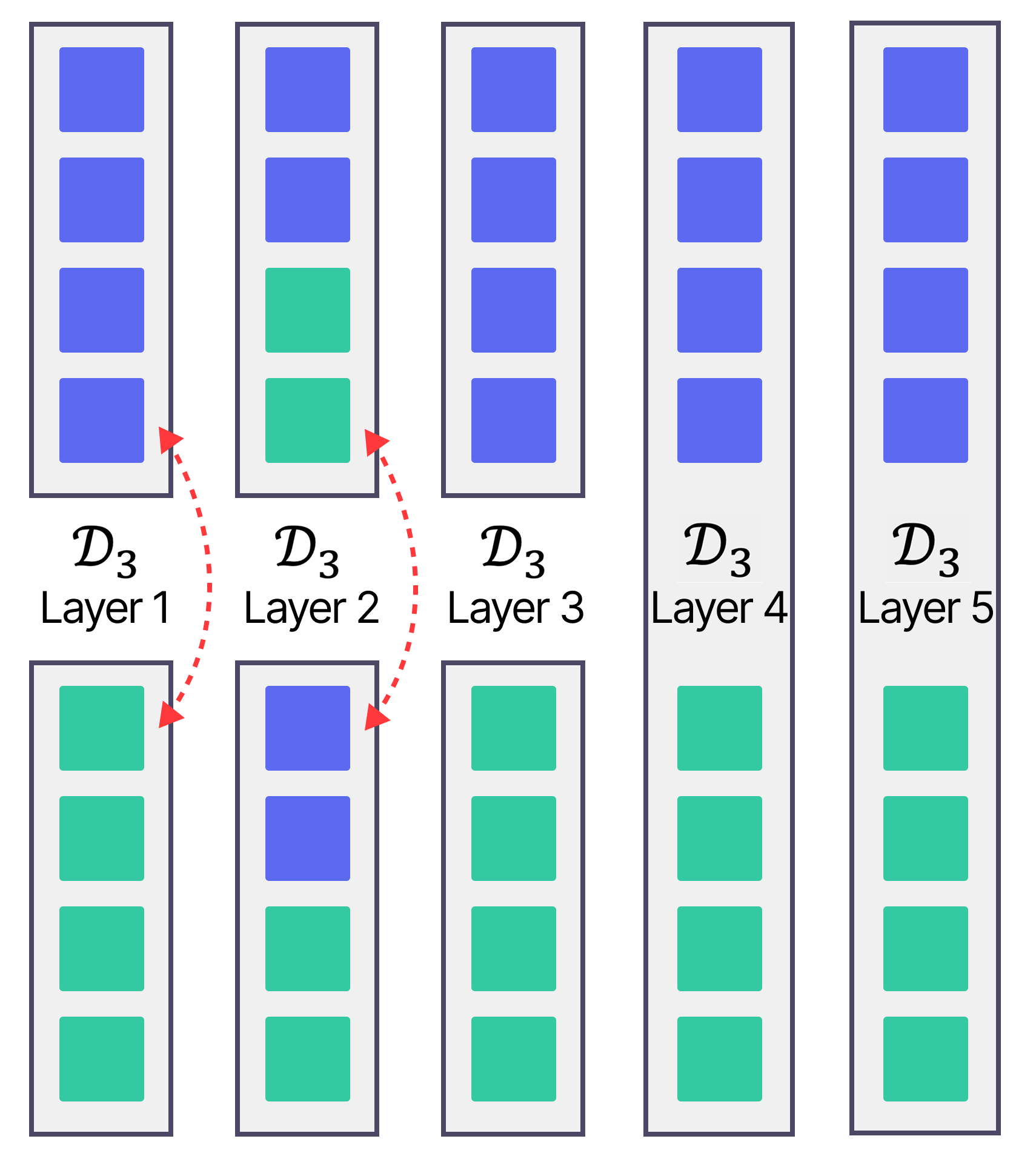}
    \vspace{-2mm}
    \caption{\textbf{Cross-view attention in $\mathcal{D}_3$.} In the first three layers of $\mathcal{D}_3$, the view-swapping permutation exchanges boundary views between adjacent groups before attention is computed.}
    \label{fig:dec_bottleneck}
    \end{center}
    \vspace{-7mm}
\end{wrapfigure}

\noindent\textbf{Cross-view decoder.}
The decoding path starts at the coarsest resolution with the block $\mathcal{D}_3$ of $L^{\text{dec}}_3$ layers, which shares the resolution and embedding dimension $d_3$ of $\mathcal{E}_3$.
Together, $\mathcal{E}_3$ and $\mathcal{D}_3$ form the bottleneck of the U-shaped network.
$\mathcal{D}_3$ is where cross-view interaction is first introduced.
We place it here because each view has only $h_3 \times w_3$ tokens at this level, keeping attention across views affordable.
Within $\mathcal{D}_3$, cross-view attention operates at two scopes.
Its first three layers apply group-wise attention, in which the $N$ views are partitioned into consecutive groups of $M_1$ views and attention is computed within each group, so that their cost grows linearly rather than quadratically with $N$.
To let information cross group boundaries, these layers alternate between the standard partition and a view-swapped partition, in which the last four views of each group, except the last group, are exchanged with the first four views of the next group before attention and restored to their original order afterward (Fig.~\ref{fig:dec_bottleneck}).
The remaining two layers apply global attention across all $N$ views, allowing full cross-view reasoning at the coarsest resolution.

The decoder then discards the register tokens and restores spatial resolution in two steps. We denote the output of decoder block $\mathcal{D}_j$ by $F^{\text{dec}}_j$ and the decoder embedding dimensions at the mid and finest levels by $d_4$ and $d_5$.
At each step, the feature map is upsampled by a factor of 2 with a transposed convolution and fused with the corresponding encoder feature map through a skip connection.
The first fusion combines the upsampled bottleneck output $F^{\text{dec}}_3$ with $F^{\text{enc}}_2$ into $F^{\text{fused}}_2 \in \mathbb{R}^{d_4 \times h_2 \times w_2}$, which is processed by the mid-level block $\mathcal{D}_2$ of $L^{\text{dec}}_2$ layers with group-wise attention over groups of $M_2$ views.
The second fusion combines the upsampled output $F^{\text{dec}}_2$ with $F^{\text{enc}}_1$ into $F^{\text{fused}}_1 \in \mathbb{R}^{d_5 \times h_1 \times w_1}$, which is processed by the finest-level block $\mathcal{D}_1$ of $L^{\text{dec}}_1$ frame-wise attention layers.

\noindent\textbf{Skip fusion.}
Each skip connection fuses the per-view encoder features $F^{\text{enc}}_j$ with the decoder features $F^{\text{dec}}_{j+1}$ from the coarser level, which are first upsampled to the resolution of $F^{\text{enc}}_j$,
\begin{align}
F^{\text{fused}}_j &= \text{SkipFuse}(F_{j+1}^{\text{dec}}, F_j^{\text{enc}}), \quad j \in \{1,2\}, \\
\text{SkipFuse}(F_{j+1}^{\text{dec}}, F_j^{\text{enc}}) &= \text{proj}\Big(\text{RCU}\big(\text{proj}_{\text{dec}}(F^{\text{dec}}_{j+1}) + \text{RCU}(\text{proj}_{\text{enc}}(F^{\text{enc}}_j))\big)\Big),
\end{align}
where $\text{proj}_{\text{dec}}$ and $\text{proj}_{\text{enc}}$ are $1\times1$ convolutions that project the two inputs to a common dimension, $\text{proj}$ is a final $1\times1$ output projection, and RCU denotes a residual convolutional unit consisting of two $3\times3$ convolutions with LayerNorm~\cite{ba2016layer} and GELU~\cite{hendrycks2016gaussian} activations and a residual connection.

\noindent\textbf{Gaussian prediction.}
The output tokens of $\mathcal{D}_1$ are passed to a linear head, which maps each of the $h_1 \times w_1$ tokens to $p_1^2$ Gaussian attribute vectors, one for each pixel in its $p_1 \times p_1$ patch, so that every input pixel receives one Gaussian.
Each vector contains the attributes defined in Eq.~\ref{eq:problem}.
Following prior work~\cite{imtiaz2025lvt, kang2025multi}, the opacity $\alpha_g$ and color $c_g$ are parameterized with spherical harmonic coefficients, which makes both of them view-dependent.
When a Gaussian is rendered from a given direction, its opacity and color are obtained by evaluating these coefficients in that direction.

\subsection{Training Objectives}
\label{sec:training}
The $N_\mathcal{G}$ predicted Gaussians are rendered into each target view $t \in \mathcal{T}$ with a differentiable rasterizer~\cite{kerbl20233dgs, ye2025gsplat}, yielding $\hat{I}_t$.
The training objective $\mathcal{L} = \mathcal{L}_{\text{img}} + \gamma \mathcal{R}_\alpha$ combines a rendering loss with an opacity regularizer:
\begin{equation}
\mathcal{L}_{\text{img}} = \sum_{t \in \mathcal{T}} \big( \mathcal{L}_{\text{MSE}}(\hat{I}_t, I_t) + \lambda\, \mathcal{L}_{\text{percept}}(\hat{I}_t, I_t) \big), \quad
\mathcal{R}_\alpha = \frac{1}{N_\mathcal{G}} \sum_{g=1}^{N_\mathcal{G}} \sigma(\alpha_g \cdot \omega_g),
\end{equation}
with $\lambda = 0.2$ and $\gamma = 5 \times 10^{-4}$.
Since view-dependent opacity can produce artifacts in novel views, we follow~\cite{imtiaz2025lvt, kang2025multi} and regularize the opacity evaluated in randomly sampled directions: $\sigma(\cdot)$ is the sigmoid function, $\alpha_g$ denotes the spherical harmonic opacity coefficients of the $g$-th Gaussian, and $\omega_g$ is a direction sampled uniformly on the unit sphere.

\section{Experiments}
\label{sec:experiments}
\subsection{Setup}
\label{subsec:setup}

\noindent\textbf{Implementation details.}
The full architectural hyperparameters are listed in Tab.~\ref{tab:arch_hyper}.
Following prior work~\cite{jin2024lvsm, kang2025multi}, our transformer layers use multi-head attention~\cite{vaswani2017attention} with pre-normalization by LayerNorm~\cite{ba2016layer}, QK-normalization~\cite{henry2020query} with RMSNorm~\cite{zhang2019root}, and no bias terms for training stability.
In cross-view attention layers, we use PRoPE~\cite{li2025cameras}, which injects relative camera poses directly into the attention mechanism, while frame-wise layers use only a normalized RoPE~\cite{su2024roformer, simeoni2025dinov3} along the spatial dimensions.
We further apply XSA~\cite{zhai2026exclusive} in all decoder layers.

\noindent\textbf{Training.}
We train our model on DL3DV~\cite{ling2024dl3dv}, a collection of real-world scene videos with camera poses obtained by COLMAP~\cite{schoenberger2016sfm, schoenberger2016mvs}.
We use 9,995 scenes in total, excluding those reserved for evaluation.
Following MVP~\cite{kang2025multi}, training proceeds in three stages.
We first train at 480$\times$256 resolution with 32 input views, then move to 960$\times$540 with 32 input views, and finally continue at 960$\times$540 with the number of input views varying from 16 to 192.
Training is performed on 16 B200 GPUs, and further details, including the schedule of the bottleneck attention layers across stages, are provided in App. ~\ref{supp:training}.

\noindent\textbf{Evaluation.}
We evaluate on the DL3DV benchmark with 16 to 256 input views, and assess cross-dataset generalization on Tanks\&Temples~\cite{Knapitsch2017tnt} and Mip-NeRF360~\cite{barron2022mip} with 32 to 128 input views.
All images are resized to 960$\times$544 to align with the patch size, with the camera intrinsics scaled accordingly. Following Long-LRM~\cite{ziwen2025long}, every 8th frame of each sequence is used as a target view, and input views are selected from the remaining frames by K-means clustering on camera poses combined with uniform sampling (see App.~\ref{supp:eval}), so the target views remain fixed as the number of input views changes. For Mip-NeRF360 at 128 views, we exclude stump and treehill, which have too few frames for this setting, and report results on the remaining 7 scenes. We report PSNR, SSIM, and LPIPS on the target views.

We compare against the feed-forward 3DGS methods Long-LRM~\cite{ziwen2025long}, iLRM~\cite{kang2025ilrm}, MVP~\cite{kang2025multi}, and tttLRM~\cite{wang2026tttlrm}, the geometry-free methods LaCT~\cite{zhang2026test} and LagerNVS~\cite{lagernvs2026}, which render novel views directly with a network instead of predicting an explicit 3D representation, and optimization-based 3DGS~\cite{kerbl20233dgs} trained for 30k iterations. All methods use ground-truth camera poses, and all feed-forward baselines are evaluated with their publicly released checkpoints, using the posed variant of LagerNVS. LaCT is trained with 64 input views, and LagerNVS with at most 10 input views on a mixture of datasets. tttLRM and LaCT are evaluated at their native resolution of 960$\times$536. LagerNVS renders at its native resolution of 512$\times$288, and its outputs are bilinearly upsampled to 960$\times$544 for evaluation. Unless otherwise noted, runtimes are measured on a single B200 GPU with FlashAttention-2~\cite{dao2023flash-v2}. For MVP and ours, we report runtimes both in eager mode and with \texttt{torch.compile}, using the same compilation settings for both models and excluding compilation time. For geometry-free methods, the reported time is the context-encoding time, since each novel view additionally requires a network forward pass. We report rendering speed in FPS, measured per target view with each method's own renderer; for Gaussian-based methods, it is the time to rasterize the predicted Gaussians into one target view. For optimization-based 3DGS, the mean rendering speed over all scenes, measured on an RTX 4090, exceeds 300\,FPS at every view count, so we report it as a lower bound. Settings that individual baselines cannot support are noted in the table captions.

\begin{table}
  \centering
  \resizebox{\textwidth}{!}{
  \begin{tabular}{l ccccc ccccc}
    \toprule
    \multirow{2}{*}{Method}
      & \multicolumn{5}{c}{\textbf{16 views}}
      & \multicolumn{5}{c}{\textbf{32 views}} \\
    \cmidrule(lr){2-6} \cmidrule(lr){7-11}
      & PSNR$\uparrow$ & SSIM$\uparrow$ & LPIPS$\downarrow$ & Time(s)$\downarrow$ & FPS$\uparrow$
      & PSNR$\uparrow$ & SSIM$\uparrow$ & LPIPS$\downarrow$ & Time(s)$\downarrow$ & FPS$\uparrow$ \\
    \midrule
    3D-GS$_{30k}$
      & 21.48 & 0.753 & 0.252 & 8min & $>$300
      & 24.43 & 0.827 & 0.191 & 8min & $>$300 \\
    \midrule
    \multicolumn{11}{l}{\textit{Feed-forward 3DGS}} \\
    Long-LRM
      & 21.05 (22.66) & 0.708 (0.740) & 0.297 (0.292) & 0.19 & \best{315}
      & 23.97 & 0.778 & 0.267 & 0.48 & \best{200} \\
    iLRM
      & 21.92 (22.91) & 0.748 (0.766) & 0.316 (0.295) & 0.24 & 300
      & 24.30 & 0.803 & 0.256 & 0.71 & 195 \\
    MVP$^*$
      & 23.76 & 0.798 & 0.239 & \best{0.05}\,/\,\best{0.03} & 260
      & 25.96 & 0.847 & 0.187 & \best{0.11}\,/\,0.06 & 165 \\
    tttLRM
      & 23.61 (23.60) & 0.777 (0.784) & 0.253 (0.255) & 1.12 & 145
      & 25.06 (25.07) & 0.818 (0.822) & 0.216 (0.215) & 2.22 & 95 \\
    Ours$^*$
      & 23.91 & \best{0.803} & 0.238 & 0.06\,/\,\best{0.03} & 260
      & 26.16 & \best{0.852} & 0.185 & 0.12\,/\,\best{0.05} & 165 \\
    \midrule
    \multicolumn{11}{l}{\textit{Geometry-free}} \\
    LagerNVS
      & 21.73 & 0.663 & 0.352 & 0.16 & 45
      & 22.14 & 0.670 & 0.335 & 0.38 & 30 \\
    LaCT
      & \best{24.96} & 0.802 & \best{0.218} & 0.49 & 30
      & \best{27.24} & 0.846 & \best{0.178} & 0.96 & 30 \\
    \bottomrule
    \addlinespace[1.0em]
    \toprule
    \multirow{2}{*}{Method}
      & \multicolumn{5}{c}{\textbf{64 views}}
      & \multicolumn{5}{c}{\textbf{128 views}} \\
    \cmidrule(lr){2-6} \cmidrule(lr){7-11}
      & PSNR$\uparrow$ & SSIM$\uparrow$ & LPIPS$\downarrow$ & Time(s)$\downarrow$ & FPS$\uparrow$
      & PSNR$\uparrow$ & SSIM$\uparrow$ & LPIPS$\downarrow$ & Time(s)$\downarrow$ & FPS$\uparrow$ \\
    \midrule
    3D-GS$_{30k}$
      & 27.34 & 0.883 & 0.146 & 8min & $>$300
      & 29.43 & 0.914 & 0.123 & 8min & $>$300 \\
    \midrule
    \multicolumn{11}{l}{\textit{Feed-forward 3DGS}} \\
    Long-LRM
      & 23.60 & 0.789 & 0.260 & 1.55 & 115
      & 21.24 & 0.739 & 0.308 & 5.58 & 65 \\
    iLRM
      & 24.44 & 0.819 & 0.240 & 2.23 & \best{120}
      & 22.98 & 0.807 & 0.249 & 7.85 & \best{70} \\
    MVP$^*$
      & 27.73 & 0.881 & 0.154 & \best{0.22}\,/\,0.13 & 100
      & 29.02 & 0.903 & 0.134 & \best{0.46}\,/\,0.29 & 60 \\
    tttLRM
      & 25.95 & 0.840 & 0.196 (0.195) & 4.54 & 70
      & 25.42 & 0.848 & 0.193 & 9.23 & 40 \\
    Ours$^*$
      & 28.12 & \best{0.888} & \best{0.150} & 0.23\,/\,\best{0.11} & 100
      & \best{29.62} & \best{0.912} & \best{0.128} & 0.48\,/\,\best{0.23} & 60 \\
    \midrule
    \multicolumn{11}{l}{\textit{Geometry-free}} \\
    LagerNVS
      & 21.93 & 0.661 & 0.333 & 1.03 & 15
      & 20.60 & 0.624 & 0.354 & 3.26 & 10 \\
    LaCT
      & \best{28.71} & 0.866 & 0.162 & 1.96 & 30
      & 29.32 & 0.870 & 0.158 & 4.06 & 30 \\
    \bottomrule
    \addlinespace[1.0em]
    \toprule
    \multirow{2}{*}{Method}
      & \multicolumn{5}{c}{\textbf{192 views}}
      & \multicolumn{5}{c}{\textbf{256 views}} \\
    \cmidrule(lr){2-6} \cmidrule(lr){7-11}
      & PSNR$\uparrow$ & SSIM$\uparrow$ & LPIPS$\downarrow$ & Time(s)$\downarrow$ & FPS$\uparrow$
      & PSNR$\uparrow$ & SSIM$\uparrow$ & LPIPS$\downarrow$ & Time(s)$\downarrow$ & FPS$\uparrow$ \\
    \midrule
    3D-GS$_{30k}$
      & 30.14 & 0.924 & 0.116 & 8min & $>$300
      & 30.39 & 0.926 & 0.114 & 8min & $>$300 \\
    \midrule
    \multicolumn{11}{l}{\textit{Feed-forward 3DGS}} \\
    Long-LRM
      & N/A & N/A & N/A & 11.4 & N/A
      & N/A & N/A & N/A & 19.6 & N/A \\
    iLRM
      & 21.68 & 0.788 & 0.264 & 16.9 & \best{50}
      & 20.63 & 0.767 & 0.281 & 29.4 & \best{40} \\
    MVP$^*$
      & 29.54 & 0.912 & 0.127 & \best{0.74}\,/\,0.50 & 40
      & 29.67 & 0.915 & 0.125 & 1.13\,/\,0.81 & 35 \\
    tttLRM
      & 24.18 & 0.833 & 0.206 & N/A & 30
      & 23.32 & 0.816 & 0.219 & N/A & 25 \\
    Ours$^*$
      & \best{30.23} & \best{0.921} & \best{0.119} & \best{0.74}\,/\,\best{0.38} & 40
      & \best{30.46} & \best{0.925} & \best{0.117} & \best{1.03}\,/\,\best{0.55} & 35 \\
    \midrule
    \multicolumn{11}{l}{\textit{Geometry-free}} \\
    LagerNVS
      & 19.48 & 0.592 & 0.378 & 6.62 & 5
      & 18.75 & 0.571 & 0.396 & 11.38 & 5 \\
    LaCT
      & 29.44 & 0.870 & 0.157 & 6.07 & 30
      & 29.44 & 0.870 & 0.158 & 8.10 & 30 \\
    \bottomrule
  \end{tabular}
  }
    \caption{\textbf{Quantitative comparisons on DL3DV (16--256 views).}
Bold: best among feed-forward methods; parentheses: numbers reported in the original papers; $^*$: view-dependent opacity.
Time is eager\,/\,compiled for MVP and ours (eager for others), and context-encoding time for geometry-free methods. FPS is rounded to the nearest 5. Long-LRM's released checkpoint produces blank renderings at 192 and 256 views, and tttLRM requires multi-GPU inference beyond 128 views; their results or runtimes are marked N/A.}
  \label{tab:dl3dv}
  \vspace{-5mm}
\end{table}

\begin{figure}[!h]
    \centering
    \includegraphics[width=1.0\textwidth]{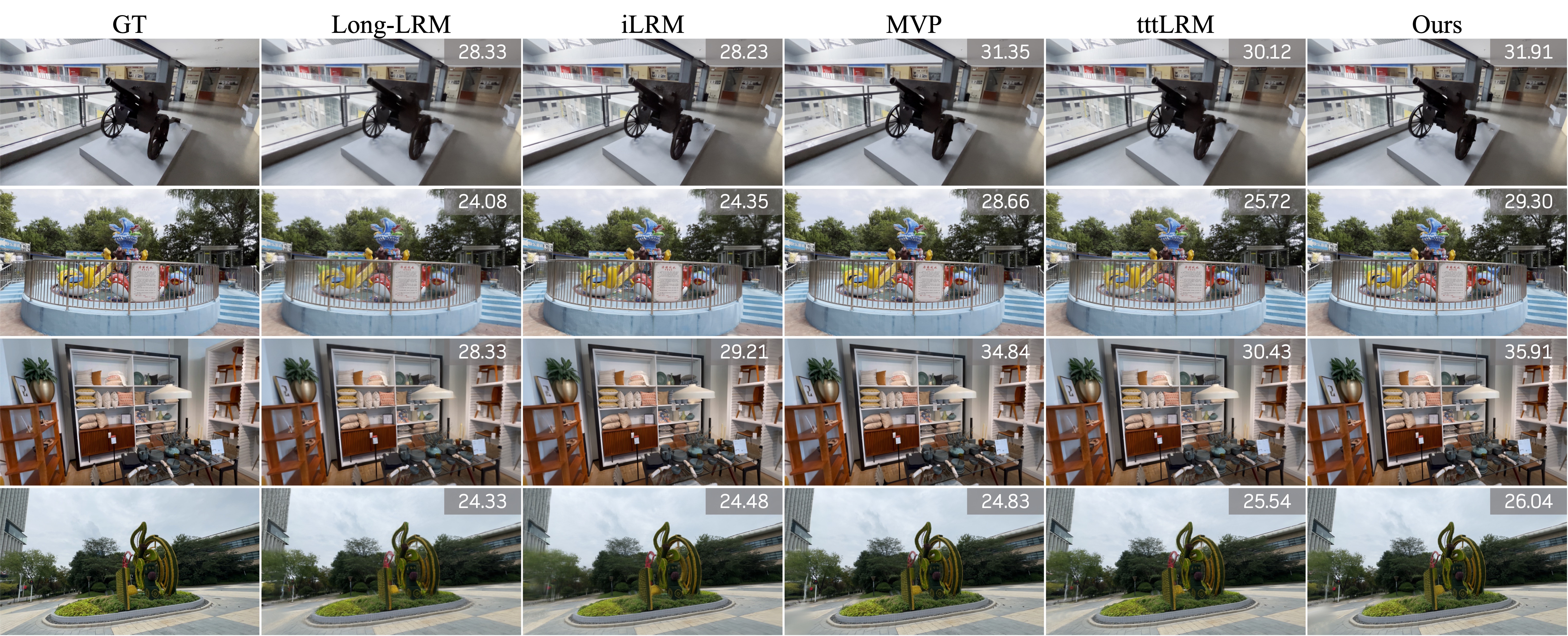}
    \caption{\textbf{Qualitative comparison between feed-forward 3DGS methods on DL3DV.} All methods use 32 input views, which matches the training setting of the feed-forward 3DGS baselines.}
    \vspace{-5mm}
    \label{fig:main_dl3dv}
\end{figure}

\begin{figure}[!h]
    \centering
    \includegraphics[width=1.0\textwidth]{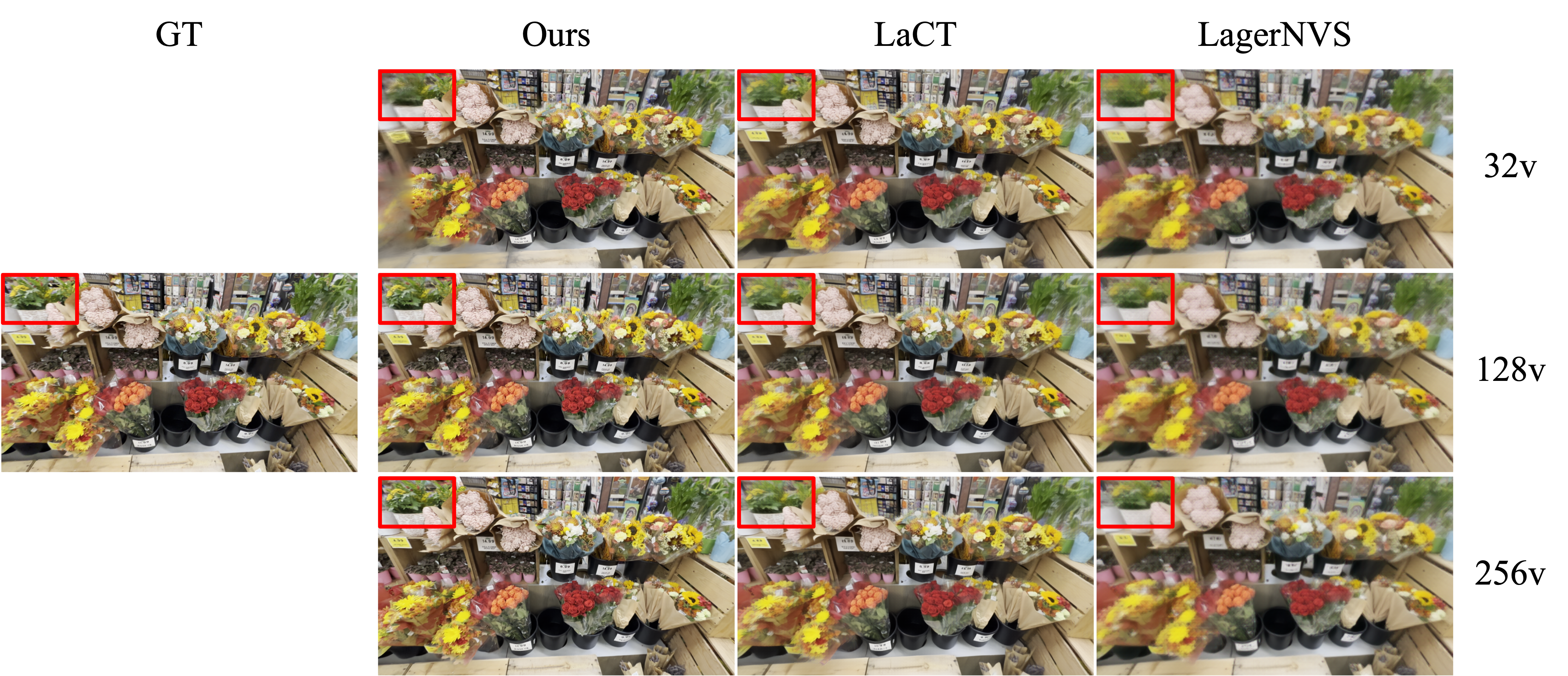}
    \caption{\textbf{Qualitative comparison with geometry-free methods on DL3DV.} From top to bottom, rows use 32, 128, and 256 input views, with the same target view in all rows. Red boxes highlight regions where the methods differ as the number of input views grows. LagerNVS renders at 512$\times$288, and its outputs are upsampled.}
    \vspace{-5mm}
    \label{fig:main_geofree}
\end{figure}

\subsection{Results}
\label{subsec:results}

\noindent\textbf{Comparison on DL3DV.}
Tab.~\ref{tab:dl3dv} compares U-MVP with prior methods on the DL3DV benchmark.
Among feed-forward 3DGS methods, U-MVP achieves the best PSNR, SSIM, and LPIPS at every view count from 16 to 256.
In PSNR, it also exceeds optimization-based 3DGS, while 3DGS retains slightly better LPIPS from 64 views and slightly better SSIM from 128 views.
With compilation, U-MVP is the fastest among the compared methods at every view count, although it is tied with MVP at 16 views at the precision reported in Tab.~\ref{tab:dl3dv}; in eager mode, its runtime is comparable to that of MVP.
The gain over MVP also grows with the number of views, from 0.15\,dB in PSNR at 16 views to 0.79\,dB at 256 views, whereas Long-LRM, iLRM, and tttLRM degrade beyond 32 or 64 views, partly because they are trained with fewer views.

Among geometry-free methods, LaCT achieves higher PSNR than U-MVP at 16 to 64 views and lower LPIPS at 16 and 32 views, while U-MVP attains higher SSIM at every view count.
From 128 views onward, U-MVP is best on all three metrics: LaCT, trained with 64 input views, saturates at around 29.4\,dB, whereas U-MVP continues to improve to 30.46\,dB at 256 views.
LagerNVS, trained with at most 10 input views, degrades beyond 32 views.
U-MVP also builds its scene representation about 8$\times$ faster than LaCT in eager mode.

\noindent\textbf{Rendering speed.}
Geometry-free methods render each novel view with a network forward pass: LaCT runs at about 30\,FPS regardless of the number of views, and LagerNVS slows from 45 to 5\,FPS as the number of views grows.
In contrast, U-MVP rasterizes its predicted Gaussians at 35 to 260\,FPS and renders faster than tttLRM and both geometry-free methods at every view count.
Long-LRM and iLRM, which keep fewer Gaussians, render faster, but at substantially lower reconstruction quality.
Optimization-based 3DGS renders fastest in our measurements, as it represents each scene with fewer than one million Gaussians, but requires about 8 minutes of per-scene optimization.

\noindent\textbf{Cross-dataset generalization.}
Tab.~\ref{tab:cross} reports results on Tanks\&Temples and Mip-NeRF360, which are not used to train U-MVP.
U-MVP achieves the best SSIM on both datasets at all view counts and the best results on all three metrics at 128 views, and the gap to MVP again widens as the number of views increases.
LaCT obtains higher PSNR at sparser settings, on Tanks\&Temples at 32 and 64 views and on Mip-NeRF360 at 32 views, while MVP shows slightly lower LPIPS at 32 and 64 views.

\begin{figure}[!h]
    \centering
    \includegraphics[width=1.0\textwidth]{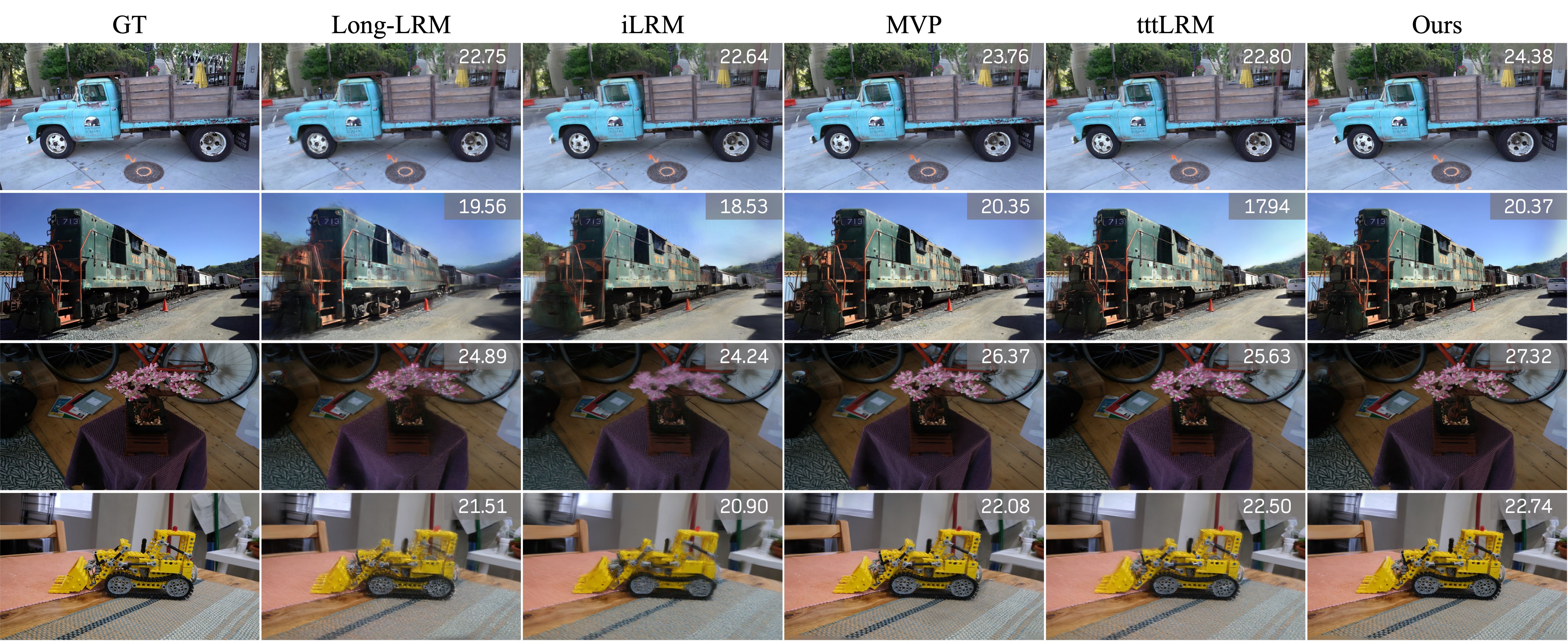}
    \caption{\textbf{Qualitative comparison between feed-forward 3DGS methods on Tanks\&Temples (top two rows) and Mip-NeRF360 (bottom two rows).} All methods use 32 input views.}
    \label{fig:main_cross}
\end{figure}

\noindent\textbf{Qualitative results.}
Fig.~\ref{fig:main_dl3dv} and Fig.~\ref{fig:main_cross} compare feed-forward 3DGS methods with 32 input views.
The differences between methods concentrate on high-frequency structures and weakly observed regions, where U-MVP recovers sharper details with fewer artifacts.
Fig.~\ref{fig:main_geofree} compares geometry-free methods across view counts.
LaCT changes little as more views are added and LagerNVS becomes increasingly blurry, whereas U-MVP recovers sharper details as the number of views grows.

\noindent\textbf{Compute allocation.}
To examine whether U-MVP shifts compute from feature aggregation to the transformer blocks, we profile it with the same decomposition and protocol as in Fig.~\ref{fig:inf_profile}. We separate the transformer blocks from the multi-scale aggregation path, which in U-MVP consists of the skip fusion modules and transposed convolutions that replace the PFA module of MVP.
All measurements are taken on a single RTX PRO 6000 GPU and averaged over 10 runs after 3 warmup iterations.
As shown in Tab.~\ref{tab:compute_alloc}, the allocation is largely reversed relative to MVP.
The transformer blocks account for roughly 70\% of the inference time at every view count, while the aggregation path takes 26--30\%.

\begin{table}[!h]
  \centering
  \resizebox{\textwidth}{!}{
  \begin{tabular}{l *{9}{c}}
    \toprule
    \multirow{3}{*}{Method}
      & \multicolumn{9}{c}{\textbf{Tanks\&Temples}} \\
    \cmidrule(lr){2-10}
      & \multicolumn{3}{c}{32 views}
      & \multicolumn{3}{c}{64 views}
      & \multicolumn{3}{c}{128 views} \\
    \cmidrule(lr){2-4} \cmidrule(lr){5-7} \cmidrule(lr){8-10}
      & PSNR$\uparrow$ & SSIM$\uparrow$ & LPIPS$\downarrow$
      & PSNR$\uparrow$ & SSIM$\uparrow$ & LPIPS$\downarrow$
      & PSNR$\uparrow$ & SSIM$\uparrow$ & LPIPS$\downarrow$ \\
    \midrule
    \multicolumn{10}{l}{\textit{Feed-forward 3DGS}} \\
    Long-LRM
      & 18.59 & 0.614 & 0.366
      & 19.44 & 0.651 & 0.334
      & 18.47 & 0.613 & 0.375 \\
    iLRM
      & 18.58 & 0.631 & 0.385
      & 19.82 & 0.692 & 0.318
      & 19.22 & 0.696 & 0.319 \\
    MVP$^*$
      & 19.54 & 0.708 & \best{0.277}
      & 21.24 & 0.761 & \best{0.221}
      & 22.36 & 0.804 & 0.184 \\
    tttLRM
      & 19.27 & 0.660 & 0.304
      & 20.43 & 0.704 & 0.270
      & 20.67 & 0.728 & 0.256 \\
    Ours$^*$
      & 19.54 & \best{0.711} & 0.281
      & 21.41 & \best{0.769} & 0.223
      & \best{22.89} & \best{0.818} & \best{0.181} \\
    \midrule
    \multicolumn{10}{l}{\textit{Geometry-free}} \\
    LagerNVS
      & 19.24 & 0.593 & 0.387
      & 19.66 & 0.596 & 0.376
      & 19.30 & 0.582 & 0.380 \\
    LaCT
      & \best{20.03} & 0.688 & 0.278
      & \best{21.80} & 0.723 & 0.251
      & 22.54 & 0.736 & 0.242 \\
    \bottomrule
    \addlinespace[1.0em]
    \toprule
    \multirow{3}{*}{Method}
      & \multicolumn{9}{c}{\textbf{Mip-NeRF360}} \\
    \cmidrule(lr){2-10}
      & \multicolumn{3}{c}{32 views}
      & \multicolumn{3}{c}{64 views}
      & \multicolumn{3}{c}{128 views} \\
    \cmidrule(lr){2-4} \cmidrule(lr){5-7} \cmidrule(lr){8-10}
      & PSNR$\uparrow$ & SSIM$\uparrow$ & LPIPS$\downarrow$
      & PSNR$\uparrow$ & SSIM$\uparrow$ & LPIPS$\downarrow$
      & PSNR$\uparrow$ & SSIM$\uparrow$ & LPIPS$\downarrow$ \\
    \midrule
    \multicolumn{10}{l}{\textit{Feed-forward 3DGS}} \\
    Long-LRM
      & 21.08 & 0.484 & 0.445
      & 21.30 & 0.499 & 0.431
      & 19.82 & 0.484 & 0.457 \\
    iLRM
      & 21.09 & 0.495 & 0.466
      & 21.60 & 0.522 & 0.444
      & 21.32 & 0.551 & 0.424 \\
    MVP$^*$
      & 22.21 & 0.587 & \best{0.355}
      & 23.72 & 0.656 & \best{0.302}
      & 25.12 & 0.736 & 0.248 \\
    tttLRM
      & 22.20 & 0.555 & 0.373
      & 23.02 & 0.600 & 0.344
      & 23.16 & 0.628 & 0.327 \\
    Ours$^*$
      & 22.31 & \best{0.590} & 0.360
      & \best{23.89} & \best{0.658} & 0.305
      & \best{25.41} & \best{0.741} & \best{0.247} \\
    \midrule
    \multicolumn{10}{l}{\textit{Geometry-free}} \\
    LagerNVS
      & 19.44 & 0.422 & 0.519
      & 19.48 & 0.424 & 0.510
      & 19.25 & 0.442 & 0.487 \\
    LaCT
      & \best{22.36} & 0.549 & 0.359
      & 23.57 & 0.581 & 0.332
      & 24.33 & 0.620 & 0.302 \\
    \bottomrule
  \end{tabular}
  }
  \caption{\textbf{Cross-dataset generalization on Tanks\&Temples and Mip-NeRF360.}
Bold: best result; $^*$: view-dependent opacity.
All models except LagerNVS, which is trained on a mixture of datasets, are trained on DL3DV only.}
  \label{tab:cross}
  \vspace{-3mm}
\end{table}

\begin{table}[h]
\centering
\renewcommand{\arraystretch}{0.9}
\small
\begin{tabular}{llccccc}
\toprule
Model & Component & 16 & 32 & 64 & 128 & 192 \\
\midrule
\multirow{2}{*}{MVP} & Transformer blocks & 34\% & 34\% & 38\% & 44\% & 48\% \\
 & Aggregation & 66\% & 66\% & 62\% & 56\% & 52\% \\
\midrule
\multirow{2}{*}{U-MVP} & Transformer blocks & 72\% & 70\% & 71\% & 72\% & 74\% \\
 & Aggregation & 28\% & 30\% & 29\% & 28\% & 26\% \\
\bottomrule
\end{tabular}
\caption{\textbf{Share of inference time by component.} The transformer blocks and the aggregation path of MVP and U-MVP are timed separately across input view counts.}
\vspace{-5mm}
\label{tab:compute_alloc}
\end{table}

\subsection{Additional Experiments}
\textbf{Gaussian redundancy.} Pixel-aligned Gaussian primitives grow in number proportionally with the number of input views, reaching 133.7M primitives per scene at 256 views. Most of them are redundant: for a median pixel, its opacity is carried by about 125 primitives from about 13 different input views. Models with view-independent opacity can remove such primitives globally by thresholding their opacity~\cite{ziwen2025long}. With view-dependent opacity, however, a primitive has no single opacity value, so low-opacity primitives can only be culled per view at render time~\cite{kang2025multi}, which leaves the stored set of primitives unchanged.

We instead select a global subset with a per-scene procedure that keeps the network fixed. We attach a gate $m_i\in[0,1]$ to the opacity of each primitive, render the input views, and score each primitive by its \emph{removal sensitivity} $s_i=\sum_c|\partial\mathcal{L}_c/\partial m_i|$ at $m_i=1$, where $\mathcal{L}_c$ is the L2 loss between the rendered and the given images of the $c$-th group of eight
input views; backpropagation yields the scores of all primitives at once. Since the importance of a primitive depends on which others remain, removing many low-sensitivity primitives at once would delete redundant copies of the same surface together. We therefore remove primitives over eight rounds on a geometric schedule toward the target keep ratio, re-scoring the survivors after each round. Finally, as the survivors no longer accumulate the opacity of the removed primitives, we add a single scalar $b$ to the DC opacity coefficient of all survivors. It is predicted in closed form from the fraction $\rho$ of primitives kept, $b=0.40\ln(1/\rho)$, with the constant fitted once to the input-view grid-search optima of 50 scenes, and after the last round refined by a small grid search around this prediction on the input views. This is applied only after selection: the scores are always computed on the uncompensated survivors, whose brightness deficit is exactly what the selection follows. Neither step updates the network weights or accesses the target views.

Tab.~\ref{tab:pruning} reports the model after round 7, the round closest to a $-0.5$\,dB PSNR drop. At this point, the model keeps 19.0--25.5\% of the primitives at a cost of about 0.5\,dB PSNR, and this fraction stays nearly constant from 64 views upward. Pruning speeds up rendering by 2.08--2.49$\times$, making the pruned model faster to render than all feed-forward baselines in Tab.~\ref{tab:dl3dv} at every view count. At 256 views, the final round keeps 21.0\% of the primitives (133.7M$\to$28.1M) at a cost of 0.57\,dB PSNR, while rendering 2.96$\times$ faster on the first scene. Since pruning relies on gradient computation and takes 149\,s per scene at 256 views, it serves as an offline compaction step for storage and rendering rather than as part of the feed-forward reconstruction.

\begin{table}[t]
\centering
\small
\renewcommand{\arraystretch}{0.9}
\setlength{\tabcolsep}{4pt}
\begin{tabular}{l cccccc}
\toprule
\# Input views & 16 & 32 & 64 & 128 & 192 & 256 \\
\midrule
Full primitives      & 8.4M & 16.7M & 33.4M & 66.8M & 100.3M & 133.7M \\
Retained primitives  & 1.6M & 3.7M & 8.2M & 16.3M & 25.6M & 34.1M \\
Retained ratio       & 19.0\% & 22.3\% & 24.5\% & 24.5\% & 25.5\% & 25.5\% \\
\midrule
$\Delta$PSNR$\uparrow$   & $-0.50$ & $-0.52$ & $-0.53$ & $-0.54$ & $-0.49$ & $-0.48$ \\
$\Delta$SSIM$\uparrow$   & $-0.0245$ & $-0.0212$ & $-0.0176$ & $-0.0148$ & $-0.0116$ & $-0.0101$ \\
$\Delta$LPIPS$\downarrow$ & $+0.0640$ & $+0.0584$ & $+0.0507$ & $+0.0439$ & $+0.0355$ & $+0.0307$ \\
\midrule
FPS                  & 533.9 & 377.3 & 226.7 & 140.2 & 99.9 & 81.0 \\
Speedup              & 2.08$\times$ & 2.30$\times$ & 2.28$\times$ & 2.44$\times$ & 2.43$\times$ & 2.49$\times$ \\
Pruning time (s)     & 1.5 & 4.3 & 12.3 & 33.8 & 74.8 & 120.4 \\
\bottomrule
\end{tabular}
\caption{\textbf{Pruning by removal sensitivity on DL3DV.} Results after round 7, the round closest to a $-0.5$\,dB PSNR drop, where the compensation scalar is the closed-form prediction (the grid search runs only after the last round). Changes and speedups are relative to the unpruned model of the same scene. Primitive counts and quality changes are averaged over 140 scenes; FPS and speedups are measured on the first scene with the protocol of Tab.~\ref{tab:dl3dv}; pruning time, cumulative up to round 7, is averaged over 20 scenes. All timings use a single B200 GPU.}
\vspace{-7mm}
\label{tab:pruning}
\end{table}

\noindent\textbf{Pose-free reconstruction.}
We further examine whether U-MVP is compatible with the pose-free setting.
Following 2Xplat~\cite{jeong20262xplat}, we pair our backbone with a camera pose regression module~\cite{lin2025depth} and evaluate on DL3DV at 960$\times$540 with 16 to 128 input views, applying the same evaluation-time pose alignment.
The predicted poses replace the ground-truth poses as the camera input to our backbone, and the backbone is adapted to them with a short finetuning stage.
As shown in Tab.~\ref{tab:pose_free_dl3dv_hr}, 2Xplat with U-MVP performs comparably to 2Xplat with MVP at sparse view counts and improves upon it as the number of views increases, following the same trend as in the posed setting.

\begin{table*}[!h]
    \centering
    \resizebox{\linewidth}{!}{
        \setlength{\tabcolsep}{2pt}
        \renewcommand{\arraystretch}{1.0}
        \begin{tabular}{@{}lccccccccccccc@{}}
        \toprule
        \multirow{2}{*}{Method} &\multirow{2}{*}{GT pose} & \multicolumn{3}{c}{16 views} & \multicolumn{3}{c}{32 views} & \multicolumn{3}{c}{64 views} & \multicolumn{3}{c}{128 views} \\
        \cmidrule(lr){3-5}\cmidrule(lr){6-8}\cmidrule(lr){9-11}\cmidrule(lr){12-14}
        & & PSNR$\uparrow$ & SSIM$\uparrow$ & LPIPS$\downarrow$
        & PSNR$\uparrow$ & SSIM$\uparrow$ & LPIPS$\downarrow$
        & PSNR$\uparrow$ & SSIM$\uparrow$ & LPIPS$\downarrow$
        & PSNR$\uparrow$ & SSIM$\uparrow$ & LPIPS$\downarrow$ \\
        \midrule
        MVP
        & \checkmark & 23.76 & 0.798 & 0.239
        & 25.96 & 0.847 & 0.187
        & 27.73 & 0.881 & 0.154
        & 29.02 & 0.903 & 0.134 \\
        U-MVP (Ours)
        & \checkmark & 23.91 & 0.803 & 0.238
        & 26.16 & 0.852 & 0.185
        & 28.12 & 0.888 & 0.150
        & 29.62 & 0.912 & 0.128 \\
        \midrule
        2Xplat (MVP)
        & & 23.61 & 0.786 & \best{0.248}
        & 25.66 & \best{0.832} & \best{0.198}
        & 27.12 & 0.859 & 0.171
        & 28.30 & 0.880 & 0.153 \\
        2Xplat (U-MVP)
        & & \best{23.68} & \best{0.787} & 0.249
        & \best{25.72} & \best{0.832} & 0.199
        & \best{27.37} & \best{0.863} & \best{0.170}
        & \best{28.69} & \best{0.885} & \best{0.151} \\
        \bottomrule
        \end{tabular}
    }
    \vspace{-3mm}
    \caption{\textbf{Pose-free reconstruction on DL3DV.} The top rows use ground-truth camera poses as input and are shown for reference. The bottom rows estimate poses with the 2Xplat framework~\cite{jeong20262xplat} using either MVP or U-MVP as the backbone. Bold indicates the better pose-free result.}
    \label{tab:pose_free_dl3dv_hr}
\end{table*}

\noindent\textbf{Pointmap estimation.}
We also examine how the bottleneck design behaves beyond novel view synthesis by applying it to pointmap estimation, which involves both depth prediction and camera pose estimation.
For this experiment, we train on BlendedMVS~\cite{yao2020blendedmvs}, ScanNet++~\cite{yeshwanth2023scannet++}, and ARKitScenes~\cite{baruch2021arkitscenes}, following the BlendedMVS training and validation splits of MapAnything~\cite{keetha2025mapanything}.
We compare three bottleneck variants that use only global attention, only group-wise attention with view swapping, or our hybrid of the two.
All variants are trained at a reduced scale under identical settings to allow a controlled comparison.

As shown in Tab.~\ref{tab:pointmap_recon} and Tab.~\ref{tab:pointmap_pose_depth}, using only global attention gives the best accuracy across most metrics, as expected from its unrestricted cross-view interaction.
Using only group-wise attention leads to a clear drop, particularly in completeness.
The hybrid design recovers much of this gap on several metrics, such as accuracy and completeness on NRGBD, and monocular depth on Bonn, while replacing most global attention layers with cheaper group-wise ones.
However, it remains behind global attention in pose accuracy on TUM and normal consistency on NRGBD.
The hybrid bottleneck retains most of the accuracy of full global attention at a lower cost, while pose estimation, which relies more on global cross-view reasoning, favors full global attention.

\begin{table*}[!h]
    \centering
    \renewcommand{\arraystretch}{0.9}
    \begin{minipage}[t]{0.43\textwidth}
        \centering
        \resizebox{\linewidth}{!}{%
        \begin{tabular}{l ccc ccc}
        \toprule
        \multirow{2}{*}{Bottleneck}
          & \multicolumn{3}{c}{BMVS~\cite{yao2020blendedmvs}}
          & \multicolumn{3}{c}{NRGBD~\cite{azinovic2022nrgbd}} \\
        \cmidrule(lr){2-4} \cmidrule(lr){5-7}
          & Acc.$\downarrow$ & Comp.$\downarrow$ & NC.$\uparrow$
          & Acc.$\downarrow$ & Comp.$\downarrow$ & NC.$\uparrow$ \\
        \midrule
        Global & 1.76 & 3.91 & 0.631 & 0.154 & 0.145 & 0.492 \\
        Group swap & 2.24 & 6.85 & 0.618 & 0.195 & 0.283 & 0.488 \\
        Hybrid (Ours) & 2.00 & 6.55 & 0.618 & 0.155 & 0.188 & 0.464 \\
        \bottomrule
        \end{tabular}%
        }
        \caption{\textbf{Pointmap reconstruction} with different bottleneck designs.}
        \label{tab:pointmap_recon}
    \end{minipage}
    \hfill
    \begin{minipage}[t]{0.54\textwidth}
        \centering
        \renewcommand{\arraystretch}{0.9}
        \resizebox{\linewidth}{!}{%
        \begin{tabular}{l ccc ccc}
        \toprule
        \multirow{2}{*}{Bottleneck}
          & \multicolumn{3}{c}{TUM~\cite{tum} pose}
          & \multicolumn{3}{c}{Bonn~\cite{bonn} monocular depth} \\
        \cmidrule(lr){2-4} \cmidrule(lr){5-7}
          & ATE$\downarrow$ & RPE trans.$\downarrow$ & RPE rot.$\downarrow$
          & AbsRel$\downarrow$ & RMSE$\downarrow$ & $\delta < 1.25$$\uparrow$ \\
        \midrule
        Global & 0.032 & 0.026 & 1.91 & 0.258 & 0.574 & 0.718 \\
        Group swap & 0.039 & 0.029 & 2.20 & 0.265 & 0.596 & 0.692 \\
        Hybrid (Ours) & 0.041 & 0.028 & 2.12 & 0.259 & 0.588 & 0.698 \\
        \bottomrule
        \end{tabular}%
        }
        \caption{\textbf{Pose and monocular depth estimation} with different bottleneck designs.}
        \label{tab:pointmap_pose_depth}
    \end{minipage}
    \vspace*{-3mm}
\end{table*}

\begin{table}[!h]
  \centering
  \resizebox{\textwidth}{!}{
  \renewcommand{\arraystretch}{0.90}
  \begin{tabular}{l *{8}{c} *{8}{c}}
    \toprule
    \multirow{1}{*}{Method}
      & Frame-wise Attn. & Multi-view Attn. & Skip & Global & Group swap & vdo
      & PSNR$\uparrow$ & SSIM$\uparrow$ & LPIPS$\downarrow$
      \\
    \midrule
    Baseline
      & $\mathcal{E}$ & $\mathcal{D}$ & RCU & o & o & o
      & 24.55& 0.801 & 0.191
       \\
   \midrule
    Alternating attn.
      &$\mathcal{E},\mathcal{D}$ & $\mathcal{E},\mathcal{D}$ &RCU & o & o & o
      & 24.38 & 0.794 & 0.196
      \\
    Reversed attn.
      & $\mathcal{D}$&$\mathcal{E}$  & RCU & o& o & o
      & 24.34 & 0.792 & 0.195
       \\
   \midrule
    w/o Skip
      &$\mathcal{E}$ & $\mathcal{D}$ & x & o& o & o
      &24.57 & 0.779  &  0.235
      \\
    Cat. $+$ linear skip
      &$\mathcal{E}$ & $\mathcal{D}$ & Cat. $+$ linear &o & o & o
      &24.47 & 0.796 &  0.199
     \\
    \midrule
    w/o Global
      & $\mathcal{E}$& $\mathcal{D}$ & RCU & x& o & o
      &24.52 &0.802  & 0.191
      \\
    $+$ w/o Group swap
      &$\mathcal{E}$ & $\mathcal{D}$ & RCU &x & x & o
      &24.33 & 0.797 & 0.195
     \\
     \midrule
     w/o View-dependent opacity
     & $\mathcal{E}$& $\mathcal{D}$ & RCU & o & o & x
      &22.48 &0.717  & 0.283
      \\
    \bottomrule
  \end{tabular}
  }
  \caption{\textbf{Ablation studies.} vdo denotes view-dependent opacity.}
  \vspace{-7mm}
  \label{tab:ablation_model_components}
\end{table}

\subsection{Ablation studies}
We conduct ablation experiments at a reduced resolution of 256$\times$256 with 16 input views to validate the key architectural components of our encoder-decoder design and view-dependent opacity (Tab.~\ref{tab:ablation_model_components}). The baseline model shares the same layer architecture as the final model but is scaled down in capacity, providing a reference for each variant.

\textbf{Multi-view attention placement.} We experiment with two variants here, one with alternating attention across both encoder and decoder, and the other placing multi-view attention in the encoder and frame-wise attention in the decoder, which is essentially the inverse of our final model design. Both variants cause a drop in quantitative metrics, which suggests that the assignment of attention types across the encoder and decoder is a critical design choice.

\textbf{Skip connections.} Removing encoder-to-decoder skip connections causes a sharp increase in LPIPS, demonstrating their necessity for recovering fine-grained detail that cannot be reconstructed by the decoder alone. Furthermore, replacing our RCU-based skip connection with simple channel-wise concatenation followed by linear projection underperforms, indicating that the non-linear residual fusion more effectively integrates encoder features into the decoder path.

\textbf{Decoder bottleneck design.} We progressively ablate $\mathcal{D}_3$ blocks by first removing the global attention layers, then additionally removing the view-swapping from the remaining group-wise attention layers. Both steps lead to monotonic degradation, with the larger drop occurring when permutation is also removed, confirming that both global attention and group swap contribute independently to cross-view reasoning at the bottleneck.

\textbf{View-dependent opacity.} Following MVP~\cite{kang2025multi}, we adopt the spherical-harmonic opacity of LVT~\cite{imtiaz2025lvt}, and verify its effectiveness in our encoder-decoder design by replacing it with a view-independent scalar. This yields the largest degradation among all ablations (PSNR $-$2.07\,dB, LPIPS 0.191$\rightarrow$0.283), consistent with LVT. We attribute this to the redundancy of pixel-aligned Gaussians: primitives from different views overlap without perfect alignment, and view-dependent opacity allows the model to suppress them from unreliable viewing directions, whereas a constant opacity blends them, causing ghosting and blur.

\section{Conclusion} We presented U-MVP, a multi-view transformer for feed-forward 3D Gaussian Splatting reconstruction that revisits the architectural foundations of MVP through a systematic investigation of computational efficiency and geometric understanding in multi-view transformers. Guided by these analyses, we redesign the architecture into a U-Net topology with an explicit separation of per-view feature extraction and cross-view geometric reasoning, enabling more effective use of the compute budget. U-MVP matches or surpasses feed-forward 3DGS and optimization-based baselines across a wide range of input views, outperforms geometry-free methods in dense view settings while rendering faster, generalizes robustly to unseen datasets, and, with compilation, is at least as fast as MVP at every tested view count. We hope that our architectural investigation and the insights derived from it provide a useful foundation for future work on scalable, high-quality feed-forward 3D reconstruction.

\begin{ack}

This work was supported by the Institute of Information \& Communications Technology Planning \& Evaluation (IITP) grant funded by the Korean government (MSIT) under the following projects: (No. RS-2024-00457882, AI Research Hub Project); (No. RS-2025-25441838, Development of a human foundation model for human-centric universal artificial intelligence and training of personnel); and (No. RS-2026-25517417, Development of Compression, Reconstruction, and Rendering Technologies for Free-viewpoint Media). This research was also supported by the Advanced GPU Utilization Support Program funded by the Government of the Republic of Korea (Ministry of Science and ICT) and by the AI Seoul Tech Research Support Program of the Seoul Future Foundation.
\end{ack}

{
\small

\bibliographystyle{plain}
\bibliography{main}
}

\clearpage

\appendix

\section{Related Works}

\textbf{Feed-Forward 3D Gaussian Splatting.}
3D Gaussian Splatting (3DGS)~\cite{kerbl20233dgs} has emerged as an efficient explicit scene representation for novel view synthesis, modeling a scene as a set of anisotropic 3D Gaussian primitives rendered with a differentiable rasterizer. While the original 3DGS formulation relies on per-scene optimization, recent feed-forward methods aim to predict Gaussian primitives directly from sparse input images, enabling generalizable reconstruction without test-time optimization. Early approaches incorporate epipolar attention~\cite{charatan2024pixelsplat} and plane-sweeping cost volumes~\cite{chen2024mvsplat, xu2025depthsplat} to achieve 3D consistency in few-shot novel view synthesis. Furthermore, pose-free methods exploit depth and correspondence priors~\cite{hong2024pf3plat} or self-supervised ego-motion estimation~\cite{kang2025selfsplat} to extend these frameworks to settings with unknown camera poses. More recently, several methods leverage the power of large transformer architectures to reformulate feed-forward 3D reconstruction as a sequence-to-sequence image-to-3DGS translation, including GS-LRM~\cite{zhang2024gs} for posed settings and subsequent pose-free extensions~\cite{ye2024noposplat, jiang2025anysplat, jeong20262xplat}.

However, the quadratic complexity of transformer self-attention with respect to the number of input views and image resolution poses a significant scalability bottleneck. To address this, subsequent works have explored linear-complexity state-space architectures~\cite{ziwen2025long}, efficient attention designs~\cite{kang2025ilrm}, and test-time training strategies~\cite{wang2026tttlrm}. Among these, MVP~\cite{kang2025multi} introduces a hierarchical attention mechanism along both the view and resolution axes, enabling scalable, high-quality 3DGS reconstruction. In this work, we build upon MVP and conduct a systematic investigation of its architectural properties, aiming to further improve the quality of feed-forward 3DGS reconstruction.

\textbf{Geometry-Free Novel View Synthesis.}
A complementary line of work bypasses explicit 3D representations and renders novel views directly with a neural network conditioned on the input images and target camera.
LVSM~\cite{jin2024lvsm} shows that large transformers with minimal 3D inductive bias can synthesize high-quality novel views, using either a decoder-only design or an encoder-decoder design with a latent scene representation.
LaCT~\cite{zhang2026test} extends this approach to long contexts with large-chunk test-time training, compressing hundreds of input views into fast weights that are queried at rendering time.
LagerNVS~\cite{lagernvs2026} instead initializes its encoder from a pre-trained 3D reconstruction network~\cite{wang2025vggt} and pairs it with a lightweight decoder for real-time rendering.
Without an explicit representation, these methods require a network forward pass for every rendered view, whereas feed-forward 3DGS methods reconstruct the scene once and render it by rasterization.
We include LaCT and LagerNVS as baselines to compare the two paradigms in terms of quality, reconstruction time, and rendering speed.

\textbf{Hierarchical Dense Prediction Backbones.}
Dense prediction tasks aim to produce high-quality, per-pixel outputs from input images, which requires capturing both fine spatial detail and long-range context. U-Net~\cite{ronneberger2015unet} has become a de facto backbone across a wide range of dense prediction problems, owing to its encoder–decoder design with skip connections. More recently, DPT~\cite{ranftl2021dpt} adapted this design to vision transformers by reassembling tokens from multiple transformer layers into image-like multi-resolution features and progressively fusing them through residual convolutional blocks, and this hierarchical fusion strategy has since been widely adopted in feed-forward 3D reconstruction methods~\cite{wang2024dust3r, wang2025vggt, lin2025depth}.  In parallel, several works have integrated transformers directly into the U-Net design itself, either at the bottleneck or as a replacement for its convolutional blocks~\cite{petit2021ut, hatamizadeh2024diffit, cao2022swinu}. Inspired by these hierarchical architectures, we explore a U-shaped multi-view transformer backbone with skip connections for feed-forward 3D Gaussian reconstruction, combining low-resolution cross-view reasoning with high-resolution pixel-aligned Gaussian prediction.

\section{Limitations}
\label{sec:limitation}
Despite its strong performance, U-MVP has several limitations. First, as a pixel-aligned model, the number of 3D Gaussians is directly tied to the input image resolution and the number of input views, which leads to redundant primitives in textureless or low-complexity regions and limits the model's ability to allocate representational capacity adaptively. Second, at sparse view counts, the geometry-free LaCT~\cite{zhang2026test} attains higher PSNR than U-MVP (16 to 64 views on DL3DV), indicating room for improvement in the sparse-view regime, although U-MVP surpasses it as the number of views grows. Third, while U-MVP demonstrates strong performance within its training distribution, it falls short of the generality expected of a real-world foundation model for geometric reconstruction. The model is trained exclusively on the DL3DV dataset, in contrast to recent feed-forward geometric foundation models that leverage over ten diverse datasets, and further assumes a static scene, limiting its applicability to the dynamic and unconstrained conditions encountered in practice. Addressing these gaps through large-scale multi-dataset training and relaxing the static-scene assumption remain important directions for future work. In addition, U-MVP relies on externally estimated poses in the pose-free setting and is not a unified model that handles posed and unposed inputs within a single network.

\section{Additional Details}
\label{subsec:appendix_details}

\subsection{Training} We train our model following the MVP framework with slight modifications, as described below:
\label{supp:training}

\begin{itemize}
    \item \textbf{First stage}: Following prior work, we train at a resolution of $480 \times 256$ for 100k iterations for 4 days using a learning rate of $2 \times 10^{-4}$. The frame interval is sampled uniformly in the range $[64, 128]$.
    \item \textbf{Second stage}: Following prior work, we increase the resolution to $960 \times 540$ and train for 65k iterations for 2 days with a learning rate of $2 \times 10^{-5}$. Input views are sampled from the full frame range, and we apply the intrinsic augmentation strategy proposed in~\cite{ziwen2025long}.
    \item \textbf{Remarks}: For training efficiency, we employ only view-swapping group permutation layers in the bottleneck until stage 2. In stage 3, two of these layers are replaced with global attention layers. Since transformer layers are independent of the number of input images, this transition introduces no additional parameters.
    \item \textbf{Third stage}: Maintaining the resolution at $960 \times 540$, we continue training for 60k iterations for about 2.5 days with the learning rate decayed from $2 \times 10^{-5}$ to $1 \times 10^{-6}$. To improve robustness across diverse view configurations, we vary the number of input views in the range $[16, 192]$. Batch size and the number of target views are adjusted based on available GPU memory. Input views are drawn from the full frame range, and the intrinsic augmentation strategy is retained throughout.

\end{itemize}

\begin{table}[!h]
    \centering
    \resizebox{0.6\linewidth}{!}{
        \begin{tabular}{cccccc}
        \toprule
        \# Input views & 16 & 32 & 64 & 128 & 192 \\
        \midrule
        Batch size (per GPU) & 10 & 6 & 3 & 1 & 1 \\
        \# Target views & 6 & 6 & 6 & 2 & 1 \\
        Ratio (\%) & 6.25 & 12.5 & 18.75 & 31.25 & 31.25 \\
        \bottomrule
        \end{tabular}
    }
    \caption{Training settings with different numbers of input views.}
    \label{tab:various_input}
\end{table}

Furthermore, we adopt a cosine learning rate scheduler and the AdamW optimizer~\cite{loshchilov2017adamw} with $\beta_1 = 0.9$, $\beta_2 = 0.95$, and a weight decay of $0.05$, which is not applied to normalization or bias parameters. We also employ an exponential moving average~\cite{ema} of model weights. Notably, to mitigate training instability observed in the first stage, we apply gradient clipping exclusively during this stage.

\subsection{Evaluation}
\label{supp:eval}
Importantly, target view indices are fixed across all input-view configurations for each scene. Target frames are obtained by sampling every 8th frame from the full sequence, with input views sampled from the remaining frames. On DL3DV, we follow prior work~\cite{ziwen2025long} and select input views by K-means clustering on camera poses for 16 to 128 views, and by uniform sampling over the remaining frames for 192 and 256 views. On Tanks\&Temples, we use the input indices of Long-LRM~\cite{ziwen2025long} at 32 views and uniform sampling at 64 and 128 views, and on Mip-NeRF360, we use uniform sampling at all view counts. Thus, as the number of input views increases, its effect on novel view synthesis quality at the target views is directly observable, with reconstruction density improving accordingly. For Mip-NeRF360 at 128 views, stump and treehill have only 109 and 123 non-target frames, respectively, and are therefore excluded.

\subsection{Implementation Details} All linear and normalization layers in the transformer blocks omit bias terms, and model weights are initialized from a zero-mean normal distribution with a standard deviation of 0.02. Camera poses are normalized to establish a consistent coordinate system and scale. A reference frame is derived from the mean camera position and viewing directions computed across all input extrinsics, and all poses are transformed accordingly. The scene is then uniformly scaled such that the maximum camera distance equals one~\cite{zhang2024gs}. We also provide detailed architectural hyperparameters in Tab.~\ref{tab:arch_hyper}.

\begin{table}[!h]
\centering
\resizebox{0.8\linewidth}{!}{
    \begin{tabular}{llc}
    \toprule
    \textbf{Category} & \textbf{Hyperparameter} & \textbf{Value} \\
    \midrule
    Token dimensions & $[d_1, d_2, d_3, d_4, d_5]$ & [256, 512, 1024, 768, 512] \\
    \midrule
    \# Encoder layers & $[L^{\text{enc}}_1, L^{\text{enc}}_2, L^{\text{enc}}_3]$ & [1, 2, 4] \\
    \midrule
    \# Decoder layers & $[L^{\text{dec}}_3, L^{\text{dec}}_2, L^{\text{dec}}_1]$ & [5 (3 group + 2 global), 2, 1] \\
    \midrule
    Attention & $[\text{Head dim.}, M_1, M_2]$ & [64, 16, 4] \\
    \midrule
    Tokenization & $[\text{Patch size } p, \text{Register tokens}]$ & [8, 4] \\
    \midrule
    Gaussians & $[\text{Color SH deg., Opacity SH deg.}]$ & [1, 2] \\
    \bottomrule
    \end{tabular}
}
\caption{Architectural hyperparameters of U-MVP.}
\label{tab:arch_hyper}
\end{table}

\section{Additional Results}

\subsection{Runtime analysis}
\begin{figure}[t]
    \centering
    \begin{minipage}[c]{0.48\textwidth}
        \centering
        \includegraphics[width=\linewidth]{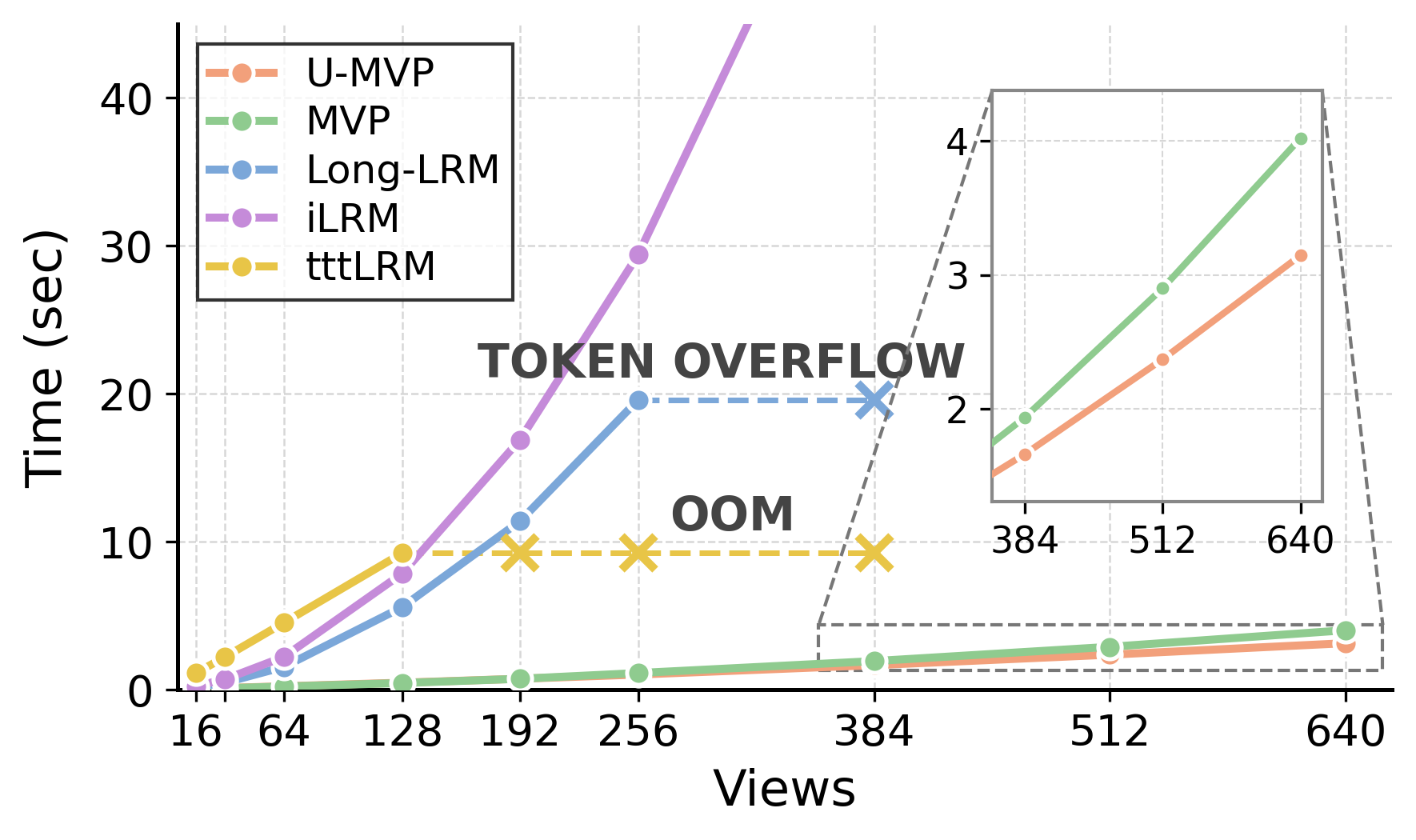}
    \end{minipage}
    \hfill
    \begin{minipage}[c]{0.48\textwidth}
        \centering
        \includegraphics[width=\linewidth]{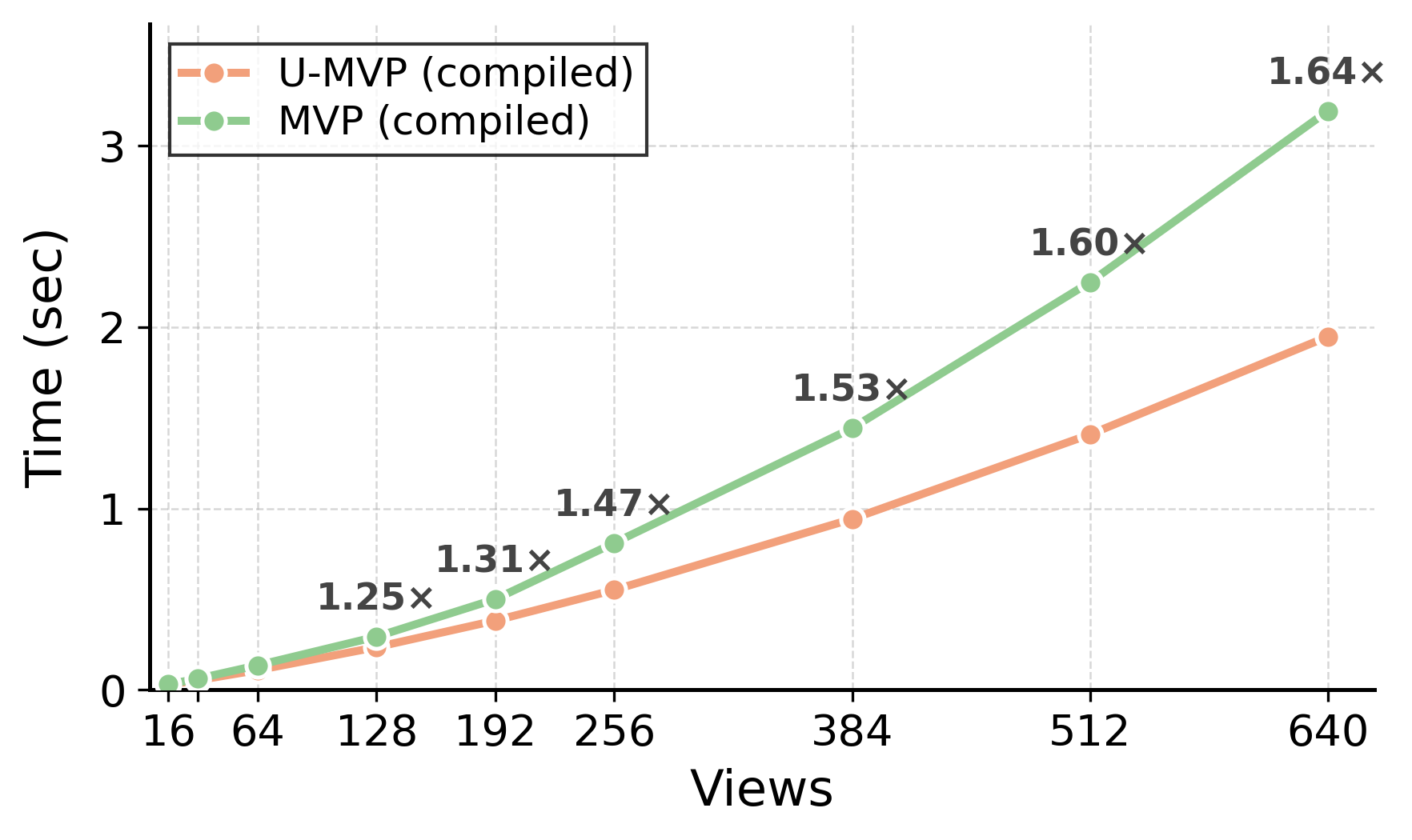}
    \end{minipage}
    \\[2mm]
    \begin{minipage}[t]{0.48\textwidth}
        \caption{\textbf{Inference time} of all feed-forward 3DGS methods in eager mode at $960\times540$ on a single B200 GPU. \texttt{OOM} denotes out-of-memory on a single GPU and \texttt{TOKEN OVERFLOW} denotes exceeding the maximum token length. Ours becomes faster than MVP beyond 192 views, reaching $1.28\times$ at 640 views.}
        \label{fig:supp_inference_time_eager}
    \end{minipage}
    \hfill
    \begin{minipage}[t]{0.48\textwidth}
        \caption{\textbf{Inference time with \texttt{torch.compile}} for MVP and ours under the same setting. Ours is faster at every view count, and the speedup grows from $1.13\times$ at 16 views to $1.64\times$ at 640 views.}
        \label{fig:supp_inference_time_compiled}
    \end{minipage}
\end{figure}

Fig.~\ref{fig:supp_inference_time_eager} and Fig.~\ref{fig:supp_inference_time_compiled} show how inference time scales with the number of input views. We conduct all measurements at 960$\times$540 resolution on a single NVIDIA B200 GPU using each method's official implementation. Although tttLRM~\cite{wang2026tttlrm} supports multi-GPU inference, we run all methods on a single GPU for a fair comparison.
In eager mode (Fig.~\ref{fig:supp_inference_time_eager}), U-MVP and MVP~\cite{kang2025multi} scale moderately with the number of views and remain below one second up to 192 views, while the latency of iLRM~\cite{kang2025ilrm} and Long-LRM~\cite{ziwen2025long} grows rapidly. iLRM approaches 30 seconds at 256 views and exceeds 60 seconds at 384 views, and Long-LRM is constrained by token overflow beyond 256 views. tttLRM also runs out of memory on a single GPU when the number of views exceeds 128. In contrast, our method scales gracefully to 640 views without any memory or token-length issues. U-MVP becomes faster than MVP from 256 views onward, and the gap widens to $1.28\times$ at 640 views (zoomed inset).
Since the other baselines are already several times slower than both in eager mode, we further compare U-MVP and MVP with \texttt{torch.compile} (Fig.~\ref{fig:supp_inference_time_compiled}). In this setting, U-MVP is faster at every view count, with the speedup increasing from $1.13\times$ at 16 views to $1.64\times$ at 640 views, demonstrating the efficiency benefits of our architectural design.

\subsection{Quantitative results}
We evaluate both U-MVP and MVP at input view counts never seen during training.
Following the evaluation protocol in Sec.~\ref{supp:eval}, we sample every 8th frame of each scene as a target view, remove these frames from the frame list, and use all remaining frames as input.
Since each scene contains a different number of frames, this yields between 272 and 368 input views per scene, roughly $1.4\times$ to $1.9\times$ beyond the largest count used in training.
Because group-wise attention requires the number of input views to be a multiple of 16 for U-MVP and 4 for MVP, we duplicate the final frames as needed.
Other baselines are excluded, as they either degrade or saturate in the dense-view setting, or fail to produce meaningful renderings at these view counts, as already observed in Tab.~\ref{tab:dl3dv}.

As shown in Tab.~\ref{tab:supp_allviews}, neither model degrades outside the training range.
Both improve over their 256-view results, indicating that reconstruction quality keeps increasing with additional views rather than deteriorating once the trained maximum is exceeded.
Moreover, the margin of U-MVP over MVP widens from $+0.79$\,dB at 256 views to $+0.88$\,dB in this setting, consistent with the trend in Tab.~\ref{tab:dl3dv} that our gains grow with the number of input views.

\begin{table}[h]
    \centering
    \small
    \setlength{\tabcolsep}{5pt}
    \begin{tabular}{l ccc ccc}
        \toprule
        \multirow{2}{*}{Method} & \multicolumn{3}{c}{256 views} & \multicolumn{3}{c}{All views (272--368)} \\
        \cmidrule(lr){2-4} \cmidrule(lr){5-7}
        & PSNR$\uparrow$ & SSIM$\uparrow$ & LPIPS$\downarrow$ & PSNR$\uparrow$ & SSIM$\uparrow$ & LPIPS$\downarrow$ \\
        \midrule
        MVP~\cite{kang2025multi} & 29.67 & 0.915 & 0.125 & 29.80 & 0.918 & 0.123 \\
        Ours & \textbf{30.46} & \textbf{0.925} & \textbf{0.117} & \textbf{30.68} & \textbf{0.928} & \textbf{0.114} \\
        \bottomrule
    \end{tabular}
    \caption{\textbf{Generalization beyond the trained number of input views on DL3DV.} ``All views'' uses every frame except the target views as input, resulting in 272 to 368 input views per scene. The 256-view results are taken from Tab.~\ref{tab:dl3dv}.}
    \label{tab:supp_allviews}
\end{table}

\subsection{Trade-off of the bottleneck design}
\label{supp:bottleneck}
We compare three variants of the bottleneck block $\mathcal{D}_3$ under an identical backbone: global attention only, grouping and swapping only, and our hybrid of both, in posed 3DGS reconstruction.
Quality is evaluated on DL3DV at 256$\times$256 with 16 input views, using a larger training batch size than the ablations in Tab.~\ref{tab:ablation_model_components}. Latency is measured at 960$\times$540 on a single RTX PRO 6000 GPU, averaged over 5 iterations after 3 warmup iterations.

\begin{figure}[t]
    \centering
    \begin{minipage}[c]{0.42\textwidth}
        \centering
        \small
        \setlength{\tabcolsep}{4pt}
        \begin{tabular}{l ccc}
        \toprule
        Bottleneck & PSNR$\uparrow$ & SSIM$\uparrow$ & LPIPS$\downarrow$ \\
        \midrule
        Global        & \textbf{26.20} & \textbf{0.844} & \textbf{0.151} \\
        Group swap    & 26.05 & 0.841 & 0.155 \\
        Hybrid (Ours) & 26.14 & 0.842 & 0.153 \\
        \bottomrule
        \end{tabular}
    \end{minipage}
    \hfill
    \begin{minipage}[c]{0.52\textwidth}
        \centering
        \includegraphics[width=\linewidth]{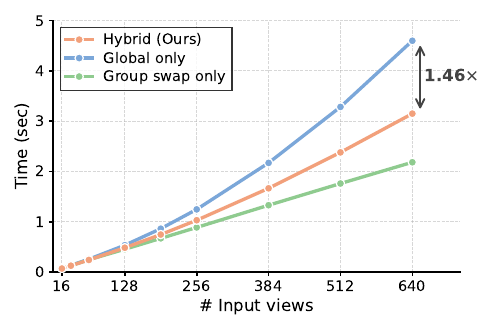}
    \end{minipage}
    \\[2mm]
    \begin{minipage}[t]{0.42\textwidth}
        \captionsetup{type=table}
        \caption{\textbf{Novel view synthesis} with different bottleneck designs on DL3DV ($256\times256$, 16 views).}
        \label{tab:supp_bottleneck}
    \end{minipage}
    \hfill
    \begin{minipage}[t]{0.52\textwidth}
        \caption{\textbf{Inference latency} of the bottleneck designs at $960\times540$ on a single RTX PRO 6000 GPU. The gap between global-only attention and our hybrid reaches $1.46\times$ at 640 views.}
        \label{fig:supp_bottleneck_latency}
    \end{minipage}
\end{figure}

As shown in Tab.~\ref{tab:supp_bottleneck}, global-only attention outperforms our hybrid by 0.06\,dB PSNR, 0.002 SSIM, and 0.002 LPIPS, while its latency gap over the hybrid widens with the number of input views, from $1.06\times$ at 16 views to $1.46\times$ at 640 views.
Removing global attention entirely is faster still, but reduces PSNR by 0.15\,dB, more than twice the gap between global-only attention and our hybrid.
Retaining two global attention layers therefore recovers most of the quality of full global attention at a fraction of its scaling cost.

 \subsection{Feature visualization}
  \label{sec:supp_feature_pca}

To examine what the Gaussian prediction head receives, we visualize the final-layer features of MVP~\cite{kang2025multi} and U-MVP, i.e., the tokens passed to the per-pixel linear Gaussian head. For
MVP, these are the outputs of the PFA module; for U-MVP, they are the outputs of the finest-level decoder $\mathcal{D}_1$. For each scene and model, we
fit a PCA jointly over the features of all 16 input views and map the first three components to RGB.

\begin{figure}[!h]
    \centering
    \includegraphics[width=1.0\textwidth]{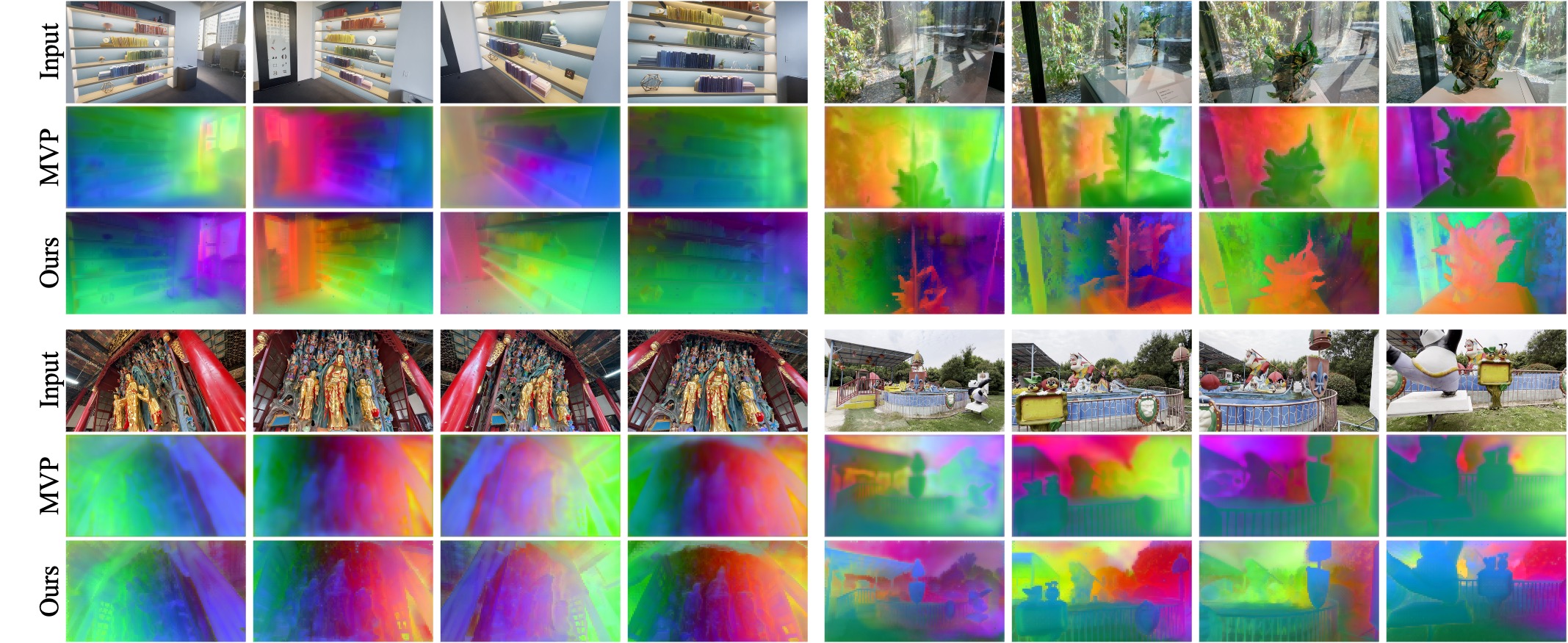}
    \caption{\textbf{PCA visualization of final-layer features} (DL3DV, 16 input views). Each block shows one scene, with input views, MVP, and
  U-MVP (Ours) from top to bottom. PCA colors are not comparable between models.}
    \label{fig:supp_feature_pca}
  \end{figure}

As shown in Fig.~\ref{fig:supp_feature_pca}, both models produce spatially coherent features that are consistent across views. MVP's features
  are spatially smooth, with diffuse object boundaries. U-MVP's features preserve sharper boundaries and finer structures, which is consistent
  with the skip connections propagating high-frequency per-view detail from the frame-wise encoder to the decoder.

\subsection{Qualitative results}

\begin{figure}[!h]
    \centering
    \includegraphics[width=1.0\textwidth]{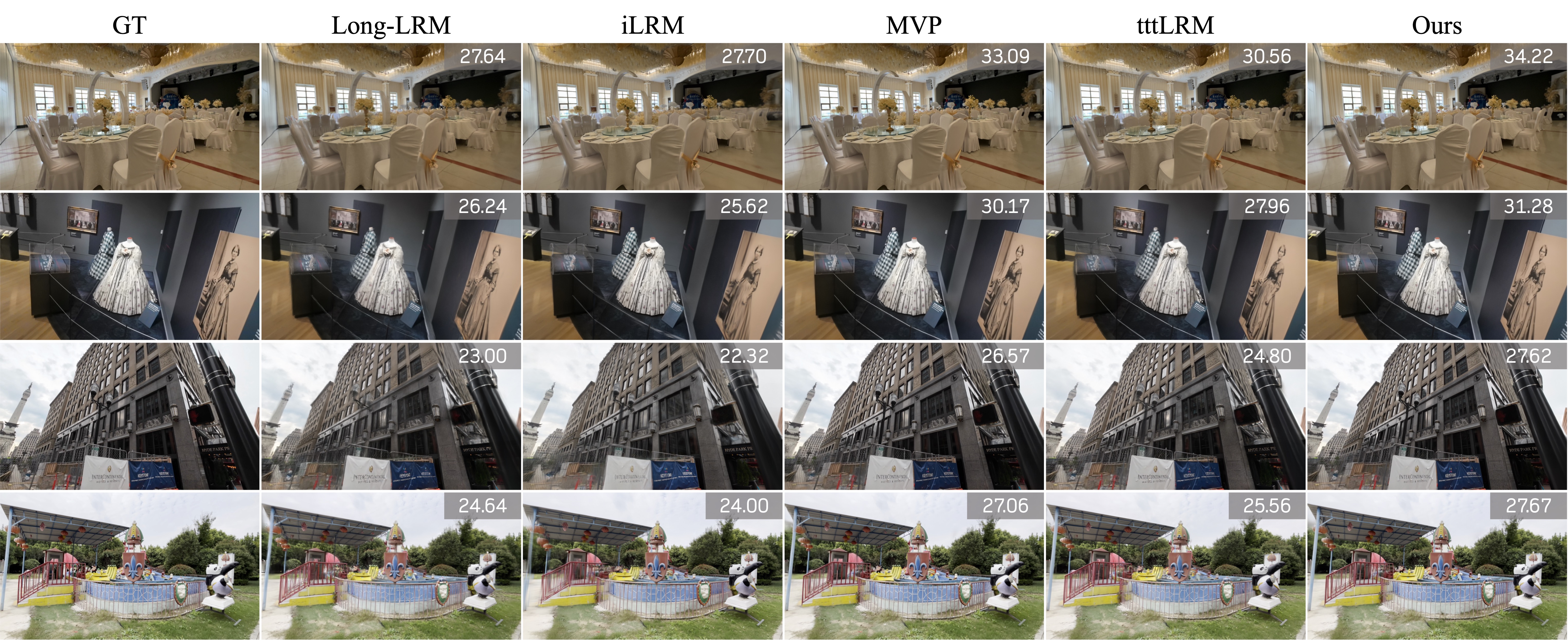}
    \caption{Qualitative results compared to feed-forward 3DGS methods on the DL3DV dataset. All methods are evaluated using 32 input views.}
    \label{fig:supple_dl3dv}
\end{figure}

\begin{figure}[!h]
    \centering
    \includegraphics[width=1.0\textwidth]{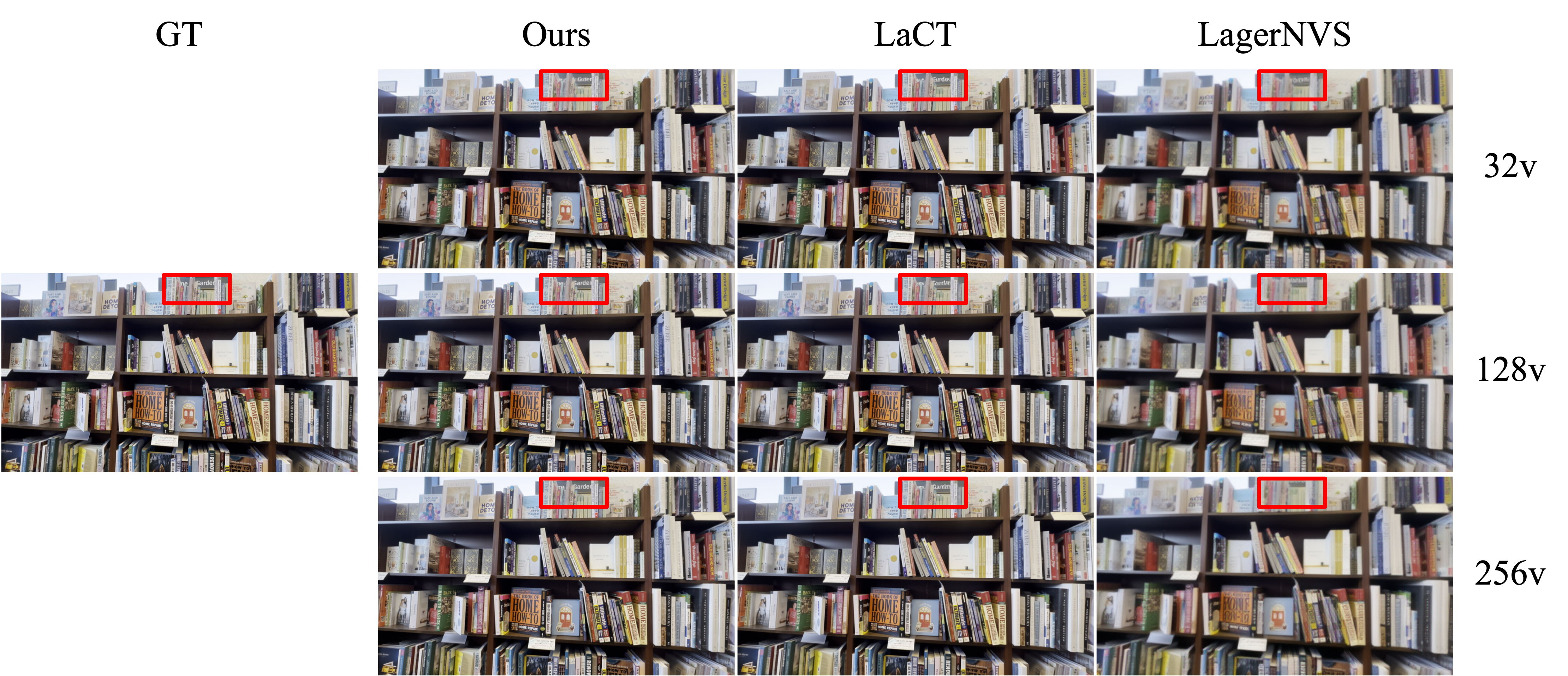}
    \caption{Additional qualitative comparison with geometry-free methods on DL3DV. From top to bottom, rows use 32, 128, and 256 input views, with the same target view in all rows. Red boxes highlight regions where the methods differ. LagerNVS renders at 512$\times$288, and its outputs are upsampled.}
    \label{fig:supple_geofree}
\end{figure}

\begin{figure}[!h]
    \centering
    \includegraphics[width=1.0\textwidth]{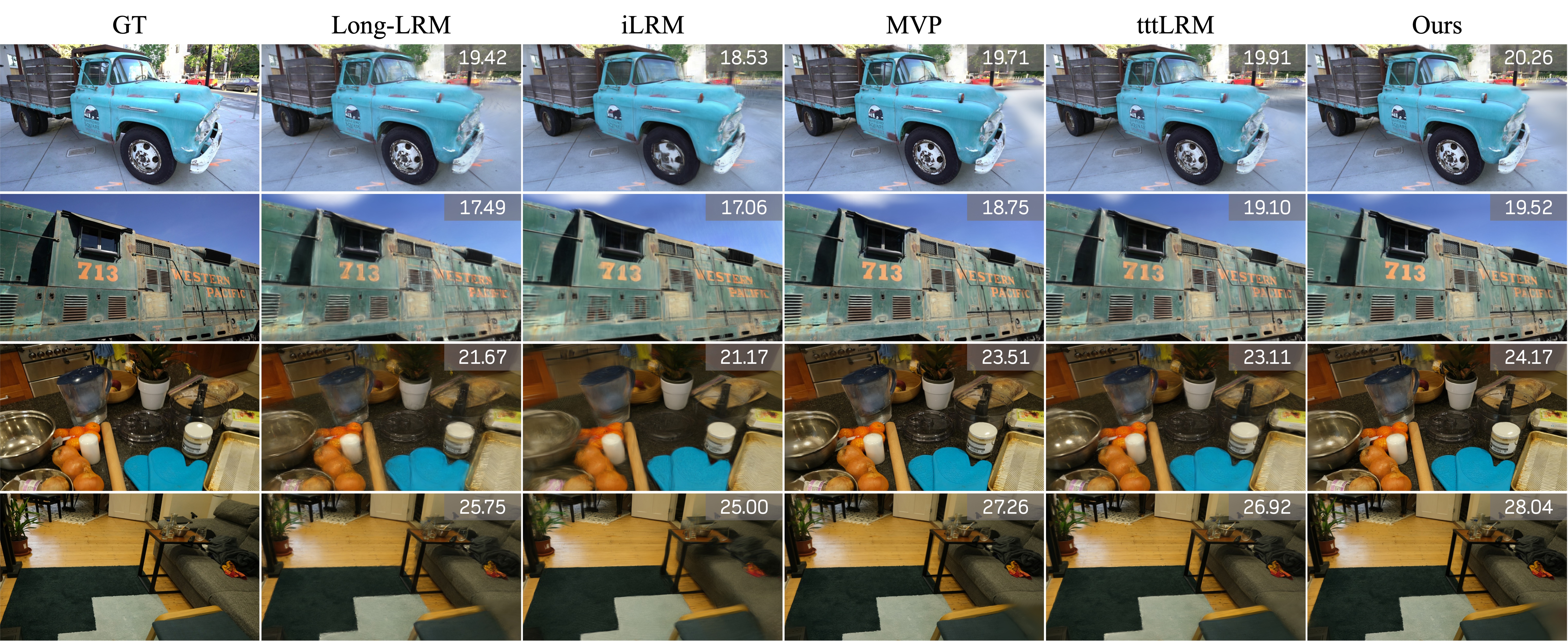}
    \caption{Qualitative results compared to feed-forward 3DGS methods on the Tanks\&Temples (top two rows) and Mip-NeRF360 (bottom two rows) datasets. All methods are evaluated using 32 input views.}
    \label{fig:supple_cross}
\end{figure}

\begin{figure}[!h]
    \centering
    \includegraphics[width=1.0\textwidth]{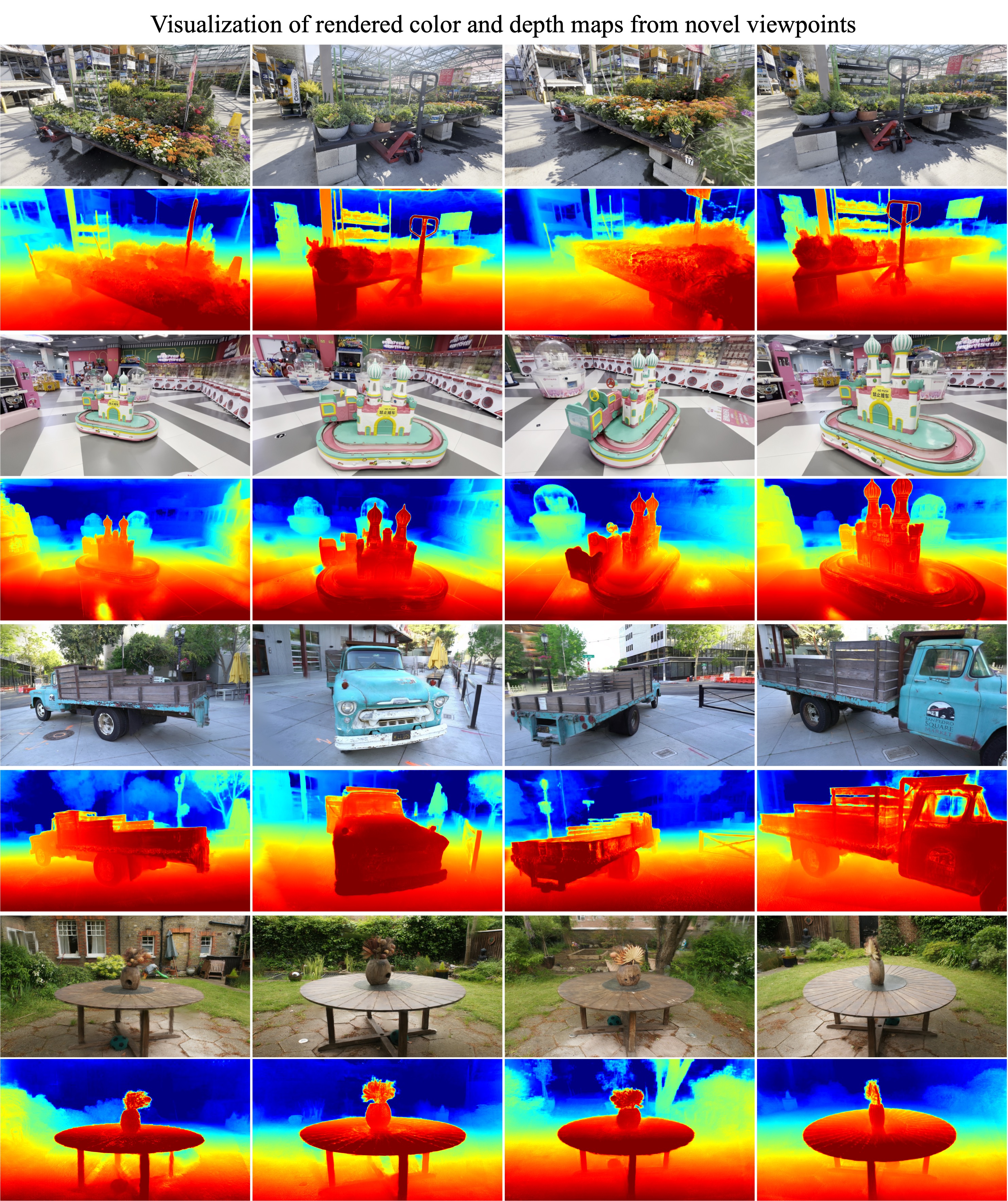}
    \caption{Visualization of rendered color and depth maps from novel viewpoints
 using 32 input views of the DL3DV dataset.}
    \label{fig:supple_depth}
\end{figure}

\clearpage

\end{document}